\documentclass[manuscript]{acmart}
\usepackage{newunicodechar}
\newunicodechar{τ}{\ensuremath{\tau}}
\newunicodechar{ρ}{\ensuremath{\rho}}
\newunicodechar{α}{\ensuremath{\alpha}}
\newunicodechar{δ}{\ensuremath{\delta}}
\newunicodechar{κ}{\ensuremath{\kappa}}
\newunicodechar{−}{\ensuremath{-}}
\newunicodechar{≥}{\ensuremath{\geq}}
\newunicodechar{√}{\ensuremath{\surd}}
\newunicodechar{⁻}{\textsuperscript{\ensuremath{-}}}
\newunicodechar{⁵}{\textsuperscript{5}}
\usepackage{tabularx}
\usepackage{array}
\setcopyright{none}
\renewcommand\footnotetextcopyrightpermission[1]{}
\acmJournal{TOIS}
\acmVolume{1}
\acmNumber{1}
\acmArticle{1}
\acmMonth{1}
\acmYear{2027}
\begin{document}
\title{Beyond Query Resampling: Reference-Pool Intervals for System Differences under LLM Relevance Judgments}
\author{Tengfei Shao}
\orcid{0000-0003-3089-5696}
\affiliation{\institution{Global Education Center, Waseda University}\city{Tokyo}\country{Japan}}
\email{tengfei.shao@toki.waseda.jp}
\begin{abstract}
Retrieval evaluations compare systems with one or a few LLM relevance judges, yet intervals that resample only queries hold the judges fixed and measure within-panel precision alone. We construct a reference-pool interval that resamples queries and draws its judge layer from a reference pool that can be kept apart from the test panel. Its target is the system difference under a stated judge pool, here the 33 LLMJudge runs (seven teams) of TREC DL 2023. In pre-specified tests within this pool, with one judge and 10 to 25 queries, the query interval covers the pool difference at 0.84–0.89 and the reference-pool interval at 0.98–0.99. In post hoc analyses with reference judges from other teams or, in TREC DL 2020 and 2019, from other model families, the reference-pool interval covers each collection's pool difference at 0.92–0.97 on average across partitions, with 10 queries drawn without replacement. On those post hoc draws, it covers more often than the query interval at every panel size tested, trading half-width for coverage. Where per-judge labels exist, evaluations should name the judge pool and report a reference-pool interval; per-judge labels released with a collection let later comparisons on the same items draw the judge layer.
\end{abstract}
\maketitle
\section{Introduction}

Test collections rank retrieval systems with relevance judgments, the costly part of building them. LLMs now produce such judgments at a fraction of the cost \citep{faggioli2023perspectives,thomas2024large,upadhyay2024umbrela}. The labels define the ground truth of a Cranfield-style evaluation, so a judge's deviation enters every system score. Validation studies use one judge or a few and report agreement with human labels and the rank correlation of the induced system orderings. Where such a study gives an interval, it resamples queries or items, sometimes pooled across prompt paraphrases \citep{thomas2024large,upadhyay2025large}. The result is attributed to ``the LLM judge'' but describes the judges drawn.

Earlier retrieval studies found system comparisons stable across human assessors. \citet{voorhees2000variations} reported a mean Kendall's τ of 0.938 between the TREC-4 ranking under the original judgments and the rankings under the other sets in a sample of 100,003 judgment sets assembled from three assessors per query. \citet{bodoff2008test} attributed 0.04\% of the variance in average precision to the system by assessor interaction. Those judges were a few trained humans giving binary labels. LLM judges differ on each count. Leniency varies widely (23\% to 76\% of pairs receive label 0 among the 33 LLMJudge runs), the scale has four levels and the judges are a draw from a larger set of models and prompts. Standard intervals for test collections treat the judges as fixed \citep{urbano2013measurement} and so measure precision within the panel drawn; the distance to another panel stays unmeasured.

We treat the judge panel as a sampling facet and construct a reference-pool interval that resamples queries and, for each query resample, draws a panel of judges from a reference pool. The 33 LLMJudge runs from seven teams \citep{rahmani2024llmjudge,rahmani2025judging} form a finite judge pool, an explicit proxy for judges drawn from a heterogeneous space of models and prompts. We draw panels of k = 1, 2, 3, 5 and 8 judges and compare each panel's report with the pool value, for system ordering and significance and for the intraclass correlation of the panel mean. Three roles recur. The test panel is the set of k judges, drawn from a test pool, whose labels produce the reported result. The reference pool is the set of judges from which an interval draws its panels. The target pool is the set of judges that defines the target value: T1 is the value over all 33 judges (8 judges in the external collections), and T2 the value over the test pool. We examine post hoc whether the reference-pool interval covers T1 when the reference pool and the test panel come from different teams or from different model families. Label reliability (ICC consistency) is distinct from validity (agreement with human labels); we study panel variability and report validity separately.

With one judge and 10 queries, the query interval covers the pool difference between two systems in 0.844 of cases and the reference-pool interval in 0.978; over 10 to 25 queries the two ranges are 0.84–0.89 and 0.98–0.99 [R] (Table S9). These tests are internal to the pool: the judge layer and the target both come from the same 33 judges. The panel dependence that motivates the interval appears at the system level. Among the system pairs significant under either of two disjoint single-judge panels, the share significant in the same direction under both is 0.33 (paired t with Holm; median over panel pairs), and the two panels order the 25 systems of the LLMJudge collection (TREC DL 2023, DL2023 below) at a median Kendall's τ of 0.75 [R] (Section 6.1; Figure 1b).

\begin{figure}[htbp]
\centering
\includegraphics[width=\linewidth,height=0.7\textheight,keepaspectratio]{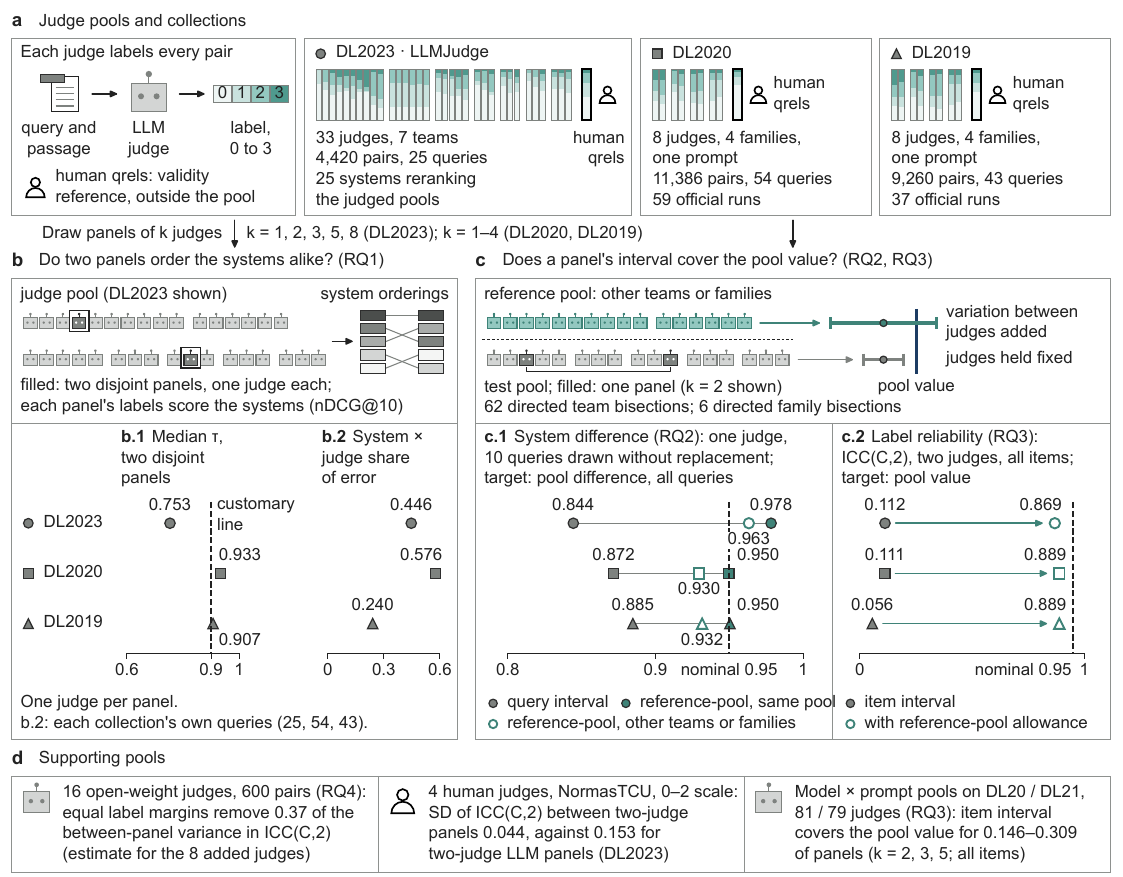}
\caption{Which judges are drawn changes system comparisons and label reliability, and panel sampling with reference pools quantifies the change. (a) Label shares per judge; outline: human qrels. (b) One judge per panel: b.1, median τ of two disjoint panels; b.2, system × judge share of error. (c) Grey: judges held fixed; teal: judges varied; open symbols take the judge layer from other teams (DL2023, 62 directed team bisections) or families (TREC DL 2020 and 2019, DL2020 and DL2019; 6 directed family bisections), filled symbols from the same pool; navy: pool value. c.1: system difference, one judge, 10 queries drawn without replacement. c.2: ICC(C,2), all items, item interval (0.112) and reference-pool allowance (0.869), read on the test panels of the team bisection (DL2023) or family bisection (DL2020, DL2019); Table 4 gives 0.123, 0.071 and 0.071 for panels drawn from the full pool. Equal-weight means over partitions. (d) NormasTCU, descriptive. The b.2 shares, external collections and hold-out designs are post hoc (Section 5.6). Pictograms in (b) and (c) are schematic, not data. Full caption: Section S-22.5.}
\end{figure}

In post hoc analyses, the reference judges come from other teams (DL2023) or other model families (TREC DL 2020 and 2019, DL2020 and DL2019 below; eight LLM judges each). With 10 queries drawn without replacement, the reference-pool interval covers T1 at 0.92–0.97, an equal-weight mean over partitions (Table 5). With replacement in the DL2023 team bisection, the three intervals cover T1 on the same draws at 0.907–0.941 (reference-pool interval), 0.887–0.903 (widened query interval) and 0.805–0.861 (query interval on the mean label of the test panel) for k = 1, 2, 3 and 5 [PH]. Coverage and half-width trade off: the reference-pool interval has the largest mean half-width of the three (Table 5).

Contributions:

\begin{enumerate}
\item \emph{Construction.} For comparisons of retrieval systems under LLM relevance judgments, we construct an interval for a system difference with three features: it is centred on the estimate of the test panel, its judge layer is drawn from a reference pool that can be kept apart from the test panel, and its target is the system difference under a stated, finite judge pool. The interval resamples queries and judges (Section 5.3). The reference-pool allowance for label reliability shares the reference-pool idea and is built differently: it adds 1.96 times the between-panel SD of a reference pool to each end of an existing interval in quadrature (Section 5.4).
\item \emph{Coverage.} Within the 33-judge pool, with one judge and 10 to 25 queries, the reference-pool interval covers the pool difference at 0.98–0.99 against 0.84–0.89 for the query interval [R] (Section 6.2). We examine post hoc whether the interval covers the difference under the stated judge pool when the reference judges come from other teams (TREC DL 2023) or from other model families (TREC DL 2020 and 2019), and compare it with the query interval and the widened query interval on the same draws [PH] (Section 6.2).
\item \emph{Diagnostics, panel dependence and a relabelling check.} The targets T1 and T2, the misses by side and the per-pair coverage show how coverage differs by design and by system pair (Sections 6.2 and 6.3). System orderings and significance conclusions are properties of the sampled panel [R]; the dependence varies with system spacing and rank position and differs in strength between the two external collections [PH] (Section 6.1). For the 8 added judges on all 600 pairs, equal-marginal relabelling lowers the between-panel variance in label reliability by about 37\% [R] at k = 2 and by 27\% [R] at k = 3 (interval includes 0), and panel specificity remains (Section 6.4).
\item \emph{Reporting practices.} Eight practices, from declaring the panel to releasing per-judge labels so that others can resample it (Section 7.2).
\end{enumerate}

\section{Related work}

\subsection{LLMs as relevance judges}

\citet{faggioli2023perspectives} set out the opportunities and risks of LLM relevance judgments. \citet{thomas2024large} evaluated prompt variants against searcher preferences, and \citet{upadhyay2024umbrela} released UMBRELA, an open-source reproduction of the Bing relevance assessor applied by \citet{upadhyay2025large} to the TREC 2024 RAG track. The LLMJudge challenge collected labels from dozens of LLM runs on one collection \citep{rahmani2024llmjudge,rahmani2025judging}. Its formal report \citep{rahmani2026llmjudge} gives per-judge agreement with human labels and leaderboard correlations, without panel sampling, intervals or variance components. \citet{clarke2024llm} and \citet{soboroff2025} argue against replacing human assessors with LLMs; we leave replacement aside. \citet{alaofi2026} find that query terms bias LLM relevance labels (their Section 3.2.3) and compare, for each of nine LLMs, the significance conclusions on system pairs with those under the human labels; each LLM replaces the human labels as a fixed judge, the NIST labels are the comparison benchmark, the test is a paired t-test per judge, and the study constructs no intervals and does not sample judges. \citet{meng2027} learn explicit LLM scoring rules. \citet{verga2024replacing} and \citet{rahmani2025judgeblender} combine diverse models and prompts in panels and ensembles. \citet{zhang2024evaluators} average the ratings of up to five LLM evaluators of recommendation explanations, and the mean correlation with user labels and the low end of its distribution over ensembles both rise as evaluators are added. \citet{chen2026autopre} select the evaluating LLMs in a qualification exam that needs no human annotation, by consistency under swapped answer positions, pertinence and self-confidence. \citet{frobe2025assessors} find that eight LLM assessors from four families agree with one another more than with human assessors, and \citet{kohli2026nine} reports correlated errors among panel members. \citet{shao2026rater} finds that the dispersion of a 12-rater LLM panel on 1,200 ELLIPSE English-learner essays added −0.0003 (95\% CI [−0.0010, 0.0004]) to the area under the ROC curve for predicting archived disagreement (two human ratings at least one rubric category apart), beyond the scale, the archived mean score and essay length. \citet{shao2026fusion} show that treating reports that share a source as independent can double count evidence when language models fuse reports, and that on exact-posterior reference worlds agreement with a count-each-source-once rule and posterior gain separate: at δ = 0 (conditionally independent reports within each source), two configurations agreed with the rule and the instruction raised their posterior mismatch by 0.044. \citet{shao2026consensus} finds that LLM agent groups replaying 100 held-out human Wason selection-task discussion groups reached full consensus more often than the human groups, by 34.0–34.1 percentage points in chat mode and 43.9–44.4 in reasoning mode across two post-unblinding sensitivity comparisons (98 and 45 groups), and that simulated consensus did not track collective accuracy. Under a reparameterization that removed the memorizable answer, the reasoning-mode agent groups agreed nearly unanimously, mostly on incorrect answers. \citet{balasubramanian2026dependence} aggregate the binary judgments of several LLM judges with an Ising model, because conditional independence among the judges is often violated. \citet{amin2027} had three LLM judges rate user personas and found moderate individual-level agreement, 0.39–0.63 at the set level, varying with context. \citet{han2026swapping} found, in a preregistered re-judging of Chatbot Arena battles, that swapping the judge changes rankings. Further work treats LLM judges as assessors. Some studies compare judgment methods: \citet{balog2025rankers} show that small differences between systems depend on the source of the judgments, \citet{arabzadeh2025benchmarking} compare judgment methods by their effect on system rankings, \citet{schnabel2025multistage} compare multi-stage LLM pipelines with human assessment, \citet{takehi2025llmassisted} allocate a limited assessment budget between human and LLM assessors and calibrate the LLM's relevance probabilities on the human labels, and \citet{dewan2026true} compare a rubric-based judgment pipeline on TREC DL and LLMJudge. Others work on synthetic test collections: \citet{rahmani2025syndl} release a synthetic test collection for passage retrieval, and \citet{turkmen2026gentrec} generate the documents of a test collection with LLMs and compare its system rankings with those of TREC collections. \citet{yu2026inflate} study overrating by LLM judges, \citet{yu2026backbone} the variation in judgments across model backbone versions and \citet{chen2026threshold} threshold priming and its mitigation via personality simulation. \citet{chen2026longjudge} benchmark LLM judges built on several base models for long-form output evaluation and report each judge's agreement with expert judgments. \citet{thomas2026validity} give a framework for the validity of retrieval evaluation.

\subsection{Assessor variation and the stability of system comparisons}

Classic studies address the stability of system comparisons under varying judgments. \citet{lesk1968relevance} posed the question. \citet{burgin1992variations} found six document representations in the same order under four sets of judgments, \citet{voorhees2000variations} quantified the stability on TREC-4, and \citet{bodoff2008test} cast it as variance components. \citet{bailey2008relevance} reported consistent but small differences in system scores and rankings among gold, silver and bronze judges, and \citet{carterette2010effect} found that simulated optimistic errors change rankings much more than pessimistic ones. \citet{parry2025a} found a τ of 0.879 for nDCG@10 orderings with graded labels on TREC DL 2019 (43 queries). The classic stability studies rest on human judges and system-level means. In ACM Transactions on Information Systems, \citet{rashidi2024impact} simulate assessor errors to study the consistency of effectiveness measures and of significance conclusions, \citet{roitero2024many} analyse statistical power as a function of the number of crowd workers, \citet{sakai2024ordering} examine the ordering of pooled web pages for gold and bronze assessments, and \citet{alaofi2026} compare LLM labels with human labels (Section 2.1). We test sampled LLM panels on a graded scale \citep{sormunen2002liberal,maddalena2017crowdsourcing,roitero2018fine} at the label and system levels, in Bodoff's variance-component format.

\subsection{Statistical inference for test collections}

\citet{bodoff2007test} introduced generalizability theory for test collections, with D studies that treat the numbers of queries and judges as design variables. \citet{urbano2013measurement} estimated generalizability coefficients with F-type intervals in a design that omits the judge facet. Other intervals target the metric value under reliable labels \citep{oosterhuis2024reliable} or resample the rows and columns of crossed data separately \citep{owen2007pigeonhole}. \citet{merlo2025cost} estimate the quality of LLM-generated relevance judgments, as their agreement with human judgments, from a sample of human assessments and attach confidence bounds to the estimate. For metrics computed from LLM labels, \citet{merlo2026modeling} build intervals with hierarchical Bayesian models and check their coverage, with the value under human labels as the target and one LLM at a time as the judge. \citet{lee2026report} combine test-set sampling with a human-calibration sample in an interval for the accuracy or win rate of the evaluated model under human labels, with the sensitivity and specificity of the LLM judge as correction quantities, and check coverage in 10,000 Monte Carlo runs and 100 random splits of Chatbot Arena data (95–99\%). Prediction-powered inference \citep{angelopoulos2023prediction} gives valid confidence intervals when a labelled sample is combined with machine-learning predictions; \citet{chatzi2024prediction} apply it to calibrate LLM judgments with human comparisons and give sets of ranks for models, which is not an interval for the difference between two systems. Our intervals also resample judges: the target is the system difference under a stated LLM judge pool, and the judge layer is drawn from a reference pool.

\subsection{Judge variance in LLM-as-a-judge evaluation}

\citet{messing2026} decomposes the error of LLM evaluation pipelines into item, prompt, judge and temperature components, with an interval that includes variance for generalising to new judges. Its judge term is a variance component of the fitted model, its coverage checks are 1,000 Monte Carlo runs on Chatbot Arena and MMLU data (AILuminate is an application of the method and Terminal-Bench a reanalysis), and coverage with judges from held-out teams or families is not examined. Its decomposition omits system by judge interactions, which it lists as a limitation. \citet{anand2026} bounds the reliability of single-judge pointwise scoring by the system by judge variance. \citet{zhu2026} rotate judges so that offsets cancel under a linear model, drawing the judges without replacement from a finite pool of five with a finite-population correction (MT-Bench, 80 scenarios; MindEval, 50 scenarios); they report no coverage check. \citet{gwet2008} gave the unconditional variance of nominal-scale agreement for randomly sampled raters. \citet{liddell2018} showed that additive effects on a latent scale produce interactions on the observed ordinal scale. \citet{pandita2026} resample items and persistent annotators separately in a multilevel bootstrap for human raters and report no coverage check. \citet{ayyagari2026pinned} resamples prompts and repeated runs of the same judge in a paired stratified bootstrap, and \citet{kumar2026probing} separates variance across models from variance within a model. \citet{vossler2026simplex} model the uncertainty of judges with a Bayesian prior and examine its coverage. \citet{xu2026judgeaware} fit a pairwise-preference model with a discrimination parameter for each judge and give Wald intervals, with coverage checked in simulations from the model itself (B = 500). \citet{mohtadi2026persona} bootstrap over systems, and not over queries or judges, in a study of persona conditioning on DL20 (54 queries) and RAG24 (86 queries) with six backbone models. \citet{lee2026better} compare, within each of three subcollections, the system rankings from pairs of its eight human assessors and four LLMs with the ranking of those eight humans, and report bootstrap intervals and equivalence tests comparing the mean Kendall's τ of human–human and human–LLM pairs without a coverage check. \citet{tong2007bootstrap} compared bootstrap procedures for standard errors of generalizability-theory variance components, so two-facet resampling has precedent. The reference-pool interval adds two elements: its judge layer is drawn from a reference pool that can be kept apart from the test panel's judges, and its target is the system difference under a stated LLM judge pool, with coverage examined under team and family splits. \citet{liu2026} provides Gtheory4LLM, a generalizability-theory R package for the judge, prompt and replicate facets of LLM judgments, without a finite judge pool or a system comparison.

\subsection{Distinction from existing work}

Studies of validity, bias and assessor variation compare labels and rankings with a reference, and studies of panels and ensembles (Section 2.1) examine the accuracy and error dependence of the aggregate. \citet{han2026swapping} measure the ranking change under a swapped judge; we measure interval coverage under a finite judge pool. Error models and intervals with a judge term (Sections 2.3 and 2.4) address absolute scores, system by judge ceilings, human annotators, metrics under reliable labels and crossed data in general, and some of them sample judges or resample two facets. The reference-pool interval differs from them in the combination of three features: its judge layer is drawn from a reference pool, its target is the difference between retrieval systems under a stated LLM judge pool, and its coverage is checked post hoc with judges from other teams or other model families (Table 1). The target is what a retrieval evaluation reports from a panel of LLM judges, defined against an explicit pool of 33 judges.

\begin{table}[htbp]
\caption{Prior work and this article by judge layer, target, coverage check and data.}
\footnotesize
\setlength{\tabcolsep}{3pt}
\begin{tabularx}{\linewidth}{>{\hsize=0.350\hsize\raggedright\arraybackslash}X>{\hsize=0.817\hsize\raggedright\arraybackslash}X>{\hsize=1.148\hsize\raggedright\arraybackslash}X>{\hsize=1.304\hsize\raggedright\arraybackslash}X>{\hsize=1.381\hsize\raggedright\arraybackslash}X}
\toprule
\textbf{Study} & \textbf{Judge layer drawn from} & \textbf{Target} & \textbf{Coverage check} & \textbf{Data} \\
\midrule
\citet{alaofi2026} & None; each LLM replaces the human labels & Significance conclusions on system pairs, compared with those under the NIST labels as benchmark & None; no intervals & TREC DL 2021 and 2022; 63 and 100 runs; 9 LLMs \\
\citet{rashidi2024impact} & Simulated assessor errors & Consistency of system orderings and significance conclusions & None; no intervals & TREC-7 (50 queries) and Robust04 (249 queries); top 50 systems of each; simulated perturbations of the official labels \\
\citet{roitero2024many} & Crowd workers, number varied & Statistical power, by power analysis & None; no intervals & TREC-8 (18 topics, 10 crowd workers per document) and WebCrowd25k (36 topics, at least 2 workers per document) \\
\citet{oosterhuis2024reliable} & None; one LLM (Flan-UL2) & Metric value under reliable labels & 500 repeats, up to 100 human-labelled validation queries & TREC DL 2019–2022 and Robust04; BM25 \\
\citet{merlo2026modeling} & None; one LLM at a time (three LLMs) & Metric value under human labels & 100 draws of 30 human-labelled queries per system & TREC DL 2019 and 2020 (97 queries); 21 systems \\
\citet{lee2026report} & None; the judge is fixed, with a separate human-calibration sample & Accuracy or win rate under human labels & 10,000 Monte Carlo runs; 100 random Chatbot Arena splits; coverage 95–99\% & Chatbot Arena \\
\citet{chatzi2024prediction} & Human-calibrated comparisons & Sets of ranks for models & Synthetic data (8 models, 300 repeats); a proxy measure on Chatbot Arena & Chatbot Arena (14,947 comparisons, 12 LLMs); 3 LLM judges, one at a time \\
\citet{messing2026} & Variance component for judges & Population mean per object and gaps between adjacent models & 1,000 Monte Carlo runs under the fitted model (Chatbot Arena, MMLU) & AILuminate, Chatbot Arena, MMLU, Terminal-Bench \\
\citet{zhu2026} & Finite pool of 5, without replacement, with finite-population correction & Expected mean score of the five-judge panel & None & MT-Bench (80 scenarios), MindEval (50 scenarios) \\
\citet{pandita2026} & Human raters, resampled jointly with items & p-values of model comparisons; annotator budget for p < 0.05 & None & DICES 350, Toxicity, D3code \\
\citet{xu2026judgeaware} & Parametric judge effects; Wald intervals & Normalised scores of the parametric model; the Wald interval also covers score differences & Simulation from the model itself, B = 500 & MT-Bench, Chatbot Arena, UltraFeedback; 45 models and 18 judges \\
\citet{mohtadi2026persona} & None; bootstrap over systems & System orderings and rank shifts & None & DL20 (54 queries), RAG24 (86 queries); 6 backbones \\
\citet{lee2026better} & All 66 pairs from eight humans and four LLMs, per subcollection & System ranking of the subcollection's eight human assessors & None; bootstrap intervals and equivalence tests for mean Kendall's τ & NTCIR WWW-2 and WWW-3 (160 topics, 36 runs); 24 human assessors; 4 LLMs \\
This article & Reference pool: same pool, other teams, or other model families & System difference under a stated LLM judge pool (T1, T2) & Same pool: DL2023 [R], DL2020 and DL2019 [PH]; other teams and families [PH] & TREC DL 2023 (33 judges, 7 teams); DL2020, DL2019 (8 judges, 4 families) \\
\bottomrule
\end{tabularx}
\par\smallskip{\footnotesize \emph{Note.} In the Judge layer column, ``None'' means that the judges are fixed. T1 and T2 are the targets defined in Section 1; [R] marks pre-specified and [PH] post hoc analyses.\par}
\end{table}

\section{Research objectives}

The objective is to build an interval for a retrieval system difference that includes judge sampling, to examine its coverage of the difference under a stated judge pool, and to measure the panel dependence that motivates it at the system and label levels.

\begin{itemize}
\item \textbf{RQ1 (system comparisons).} Do system rankings, significance conclusions and nDCG@10 differences change with the sampled panel? How large is the system by judge component relative to human judges, and does the dependence recur in two further collections?
\item \textbf{RQ2 (system intervals).} Do reference-pool intervals (which resample queries and judges) cover the pool difference between two systems? Does coverage persist when the reference and test pools come from different teams or families, and how does it depend on query sampling?
\item \textbf{RQ3 (label reliability).} How often do item and query intervals cover the pool value of label reliability for two to eight judges in three collections? How does the allowance from a reference pool transfer across teams?
\item \textbf{RQ4 (mechanism).} How much between-panel variation in label reliability disappears when judges' label margins are equalised, and does a system by judge component remain?
\end{itemize}

\section{Data and judges}

The LLMJudge pool is the main data source (Table 2).

\begin{table}[htbp]
\caption{Data sources, judges and their use.}
\scriptsize
\setlength{\tabcolsep}{3pt}
\begin{tabularx}{\linewidth}{>{\hsize=0.815\hsize\raggedright\arraybackslash}X>{\hsize=1.111\hsize\raggedright\arraybackslash}Xrrlrr>{\hsize=1.074\hsize\raggedright\arraybackslash}X}
\toprule
\textbf{Source} & \textbf{Judges} & \textbf{Queries} & \textbf{Pairs} & \textbf{Scale} & \textbf{Systems} & \textbf{Leniency variance\textsuperscript{a}} & \textbf{Used for} \\
\midrule
\addlinespace[2pt]
\multicolumn{8}{l}{\textbf{Judge pools with system-level readings}} \\
LLMJudge, TREC DL 2023 & 33 LLM judges, 7 teams, 3 model families & 25 & 4,420 & 0–3 & 25 & 0.139 & RQ1, RQ2, RQ3, RQ4 \\
Fröbe et al., DL2020 & 8 LLM judges, 4 model families, one prompt & 54 & 11,386 & 0–3 & 59\textsuperscript{b} & – & External replication for RQ1, RQ2, RQ3\textsuperscript{c} \\
Fröbe et al., DL2019 & 8 LLM judges, 4 model families, one prompt & 43 & 9,260 & 0–3 & 37\textsuperscript{b} & – & External replication for RQ1, RQ2, RQ3\textsuperscript{c} \\
\addlinespace[2pt]
\multicolumn{8}{l}{\textbf{Supporting pools}} \\
Open-weight judges & 16 LLM judges & 25 & 600 & 0–3\textsuperscript{d} & 25 & 0.119 & RQ4; robustness for RQ1 \\
Arabzadeh and Clarke, DL20 & 81 LLM judges (model × prompt) & 54 & 1,202 & 0–3 & – & – & External replication for RQ3\textsuperscript{c} \\
Arabzadeh and Clarke, DL21 & 79 LLM judges (model × prompt) & 53 & 1,633 & 0–3 & – & – & External replication for RQ3\textsuperscript{c} \\
\addlinespace[2pt]
\multicolumn{8}{l}{\textbf{Human references}} \\
TREC DL 2023 human qrels & 1 human label per pair & 25 & 4,420 & 0–3 & 25 & – & Validity reference (RQ1) \\
NormasTCU & 4 human judges & 43 & 675 & 0–2 & – & 0.012 & Reference for RQ3 and RQ4 \\
Bodoff (2008), TREC-4 & Trained human assessors & 48 & – & Binary & 33 & – & Reference for RQ1 (published variance components) \\
\bottomrule
\end{tabularx}
\par\smallskip{\footnotesize \emph{Note.} A dash marks a quantity that does not apply, is not available or was not computed. Pairs are query–passage pairs, or judged items for the Arabzadeh and Clarke and Fröbe et al. releases. The seven LLMJudge teams contribute NISTRetrieval 6, Olz 5, RMITIR 3, TREMA 10, h2oloo 3, prophet 3 and willia 3 runs. \textsuperscript{a} Variance across judges of $\lambda_j$, the sign-reversed mean of the standard-normal cut points implied by a judge's label margin (Section 5.1). \textsuperscript{b} Official runs submitted to TREC. \textsuperscript{c} Post hoc analysis [PH]. \textsuperscript{d} Labels are the argmax of each judge's label probabilities; Study 2 also uses the continuous score E (Section 4.3).\par}
\end{table}

\subsection{LLMJudge judges and human labels}

The LLMJudge benchmark \citep{rahmani2024llmjudge,rahmani2025judging} releases 33 run files from seven teams. They label the same query–passage pairs of the TREC 2023 Deep Learning passage task (DL2023) \citep{craswell2025overview} over MS MARCO \citep{bajaj2016msmarco} on a 0–3 scale. By the organisers' table, the runs use three model families: Llama-3-Instruct in 19 runs, GPT-4o in 7, and a TREMA pipeline of ChatGPT-3.5 and Flan-T5-large in 7. Six of the seven teams use Llama-3-Instruct 8B. Table S66 lists each run's model; TREMA's own report assigns two of its runs to Llama-3-Instruct 8B instead \citep{farzi2024best}. Runs within a team are variants of that team's approach. Three of the 4,423 judged pairs for the 25 test queries have a run label outside 0–3 and are removed, leaving a fully crossed 4,420 × 33 label matrix. Leniency differs widely: the mean label runs from 0.31 to 1.46. Each pair also has one human label from the TREC qrels, the validity reference outside the judge pool.

\subsection{Retrieval systems}

We built 25 retrieval and reranking systems: five lexical, eleven bi-encoders, six cross-encoders and three reciprocal rank fusions (Section S-22.1). They are public models, and they rerank the judged passages of each query, a condensed list \citep{sakai2007alternatives}. NIST archives the official DL2023 runs in a password-protected area under a use agreement; public models let the system runs be redistributed with the reproducibility package. No judge is an evaluated system, which avoids direct self-assessment \citep{clarke2024llm}. Under the pool labels, nDCG@10 ranges from 0.54 (query likelihood) to 0.83 (monoT5 cross-encoder).

\subsection{Open-weight judges}

Open-weight models that return label probabilities $p_0, \ldots, p_3$ score a 600-pair subset: the label is the argmax and the continuous score is $E = \sum_c c\,p_c$. The 16 judges are model by prompt combinations, eight from a pilot and eight added under a frozen plan, after one listed model failed to load (Section S-22.1). The frozen deletion rule, applied per judge (a clarification made after the freeze, Section 5.6), removed two judges whose median digit probability mass fell below 0.50.

\subsection{Human judges in NormasTCU}

NormasTCU \citep{fernandes2027normastcu} releases the judgments of four human judges (0–2 scale) on Brazilian Portuguese legal documents. We analyse its fully crossed subset of 675 pairs from 43 queries.

\subsection{DL20 and DL21 LLM judgments}

The DL20 and DL21 pools of \citet{arabzadeh2025a} give an external replication [PH]; we read them as finite pools (Section S-16).

\subsection{DL2020 and DL2019 with eight LLM judges and official runs}

For an external replication [PH] we use the TREC DL 2020 and 2019 data of \citet{frobe2025assessors}: qrels, official runs and the 0–3 labels of eight LLM judges. They come two each from Anthropic, Google, Meta and OpenAI (Table S53) and all use one UMBRELA zero-shot prompt \citep{upadhyay2024umbrela}. The design is fully crossed, and we read the judges as a finite pool of four model families.

\section{Method}

\subsection{Targets and threshold model}

Analyses pre-specified in the frozen analysis plan are marked [R] and are confirmatory; analyses added after the freeze are marked [PH] and are exploratory, the frozen plan's term for them (Table S39); Section 5.6 lists the results that were known at the freeze. A judge j is any entity that assigns relevance labels $Y_{ij} \in \{0, 1, 2, 3\}$ to items i, the query–passage pairs. A panel is a set of k judges whose label for an item is the mean of its members' labels. The judge facet's universe of generalisation \citep{cronbach1972,brennan2001} is the population from which an evaluation's judges could be drawn. The 33 LLMJudge runs are a finite stand-in for it, which we call the judge pool.

Label reliability is the consistency-type intraclass correlation of the panel mean, ICC(C,k) \citep{shrout1979,mcgraw1996}. The pool value is $\rho_{\text{pool}}(k) = \sigma^2_I / (\sigma^2_I + \sigma^2_{IJ} / k)$, computed from the variance components of all 33 judges, with item component $\sigma^2_I$ and item by judge residual $\sigma^2_{IJ}$. Coverage of the pool value is the share of intervals that contain it. For systems, the targets are the ordering by nDCG@10 and the difference between two systems. A panel's system difference uses its mean label as gain, and the pool difference uses the mean label of all 33 judges.

A judge's label arises from a latent judgment:

\begin{equation}
Z_{ij} = \tau_i + \lambda_j + \varepsilon_{ij}, \qquad Y_{ij} = \sum_{c=1}^{3} \mathbf{1}\{Z_{ij} > \gamma_c\}.
\end{equation}

Here $\tau_i$ is the relevance of item i, $\lambda_j$ the leniency of judge j (positive means lenient), $\varepsilon_{ij}$ noise, and $\gamma_1 < \gamma_2 < \gamma_3$ the cut points shared by all judges. We measure $\lambda_j$ as the sign-reversed mean of the standard-normal cut points implied by a judge's label margin. In linear contrasts of continuous scores, additive leniency cancels. With graded labels, it becomes an item by judge interaction concentrated near the cut points, which can survive aggregation into a system contrast (Section S-22.2). Two predictions follow. H1: The system by judge variance is larger under thresholded than under equalised scoring. H2: System pairs that differ most in exposure to boundary items vary most across judges. Interval (a) targets the panel's own coefficient; its population value equals the pool's when covariance-to-variance ratios match, as for every panel under a homogeneous additive model. Threshold scoring makes residual variance differ by judge, from 0.18 to 1.21 in LLMJudge [PH] (Table S72, Section S-22.2).

We call an interval panel-aware when it includes the variation between judges, by resampling them or by a variance term for them: the reference-pool interval for system differences (Section 5.3) and, for label reliability, intervals d1 to d4 and the reference-pool allowance (Section 5.4).

\subsection{Panel sampling}

Study 1 (labels) draws panels of k = 2, 3, 5 and 8 judges from the 33 [R] (Table S7). For k = 2 it uses all 528 pairs, and for each larger k, 1,000 random distinct panels (fixed seed). Items are subsampled to n = 200, 800, 2,000 and 4,420, stratified by query. Study 3 (systems) uses k = 1, 2, 3, 5 and 8. For k = 1 it takes the 528 pairs of distinct judges, and for each k ≥ 2, 1,000 pairs of disjoint panels.

\subsection{System level}

\emph{Metrics.} Systems are scored with nDCG@10 (primary), nDCG@20 and MAP (relevant: label 2 or more) on each query's judged passages \citep{jarvelin2002cumulated}.

\emph{Variance components.} Analysis of variance over systems, queries and the 33 judges gives the nDCG@10 components [R] (Table S12). Negative component estimates are set to zero before the shares are formed. The human qrels, a single human label set, give a separate system by query reference with three components (system, query, and the system by query interaction confounded with the residual). With $n_q$ queries and k judges, the relative-error variance is $\sigma^2_\delta = \sigma^2_{sq} / n_q + \sigma^2_{sj} / k + \sigma^2_{\text{res}} / (n_q k)$ and $E\rho^2 = \sigma^2_s / (\sigma^2_s + \sigma^2_\delta)$. The system by judge component has share $\sigma^2_{sj} / (k\,\sigma^2_\delta)$ of the relative error. The same formulas apply to \citet{bodoff2008test} [PH] (Table 3).

\emph{Aggregation order [PH].} The projection is the mean of the judges' own nDCG@10 (B), whereas panels average labels first (A); they coincide at k = 1 (Section S-11).

\emph{Rank agreement.} Kendall's τ \citep{kendall1938new}, $\tau_{\mathrm{AP}}$ \citep{yilmaz2008new} and top-10 τ compare disjoint panels and the human qrels; τ is read against 0.9 and 0.8 \citep{voorhees2000variations,voorhees2001evaluation} [R] (Tables S10, S16).

\emph{Significance.} All 300 system pairs receive a paired t-test and a Wilcoxon signed-rank test, each two-sided at α = 0.05 \citep{smucker2007comparison,urbano2019statistical}, with and without Holm correction \citep{holm1979,carterette2012multiple}. The paired t-test has n − 1 degrees of freedom over the n queries; the Wilcoxon test drops zero differences and uses the exact null distribution when there are no zeros or ties and the normal approximation otherwise; a system pair whose differences are all zero receives p = 1. \citet{urbano2026stop} argues that the Wilcoxon signed-rank test can lose control of the Type I error rate in IR evaluation. Both tests are pre-specified, and Tables S13 to S15 report the paired t-test readings beside the Wilcoxon readings. For pairs significant under either of two disjoint panels we report the same-direction share and the reversals. Against the human qrels we report true-positive and false-positive rates \citep{otero2025}. Power at 25 queries follows \citet{sakai2016statistical} [R] (Tables S11, S13 to S15, S19 to S21).

\emph{Interval coverage.} Each draw takes a random panel and 10, 15, 20 or 25 queries; the target is the pool difference over all 25 queries. For k = 1 each cell draws 200 of the 528 pairs of the 33 judges without replacement and takes the member of each pair that comes first in run-name order as the test judge, so judges enter the k = 1 cells with unequal weights; Section S-28 repeats these cells with every judge as the test judge equally often [PH]. The query interval resamples queries and holds the panel fixed. The reference-pool interval resamples two layers, queries and judges: it also redraws, for each query resample, a panel of k judges from the reference pool, which in this design is the full pool [R] (Table S9). Let $D_q$ be the test panel's difference between the two systems in query q and $\hat\theta = n_q^{-1}\sum_q D_q$ its mean over the $n_q$ queries used. Replicate b resamples the queries with replacement, which gives counts $c_{bq}$, and draws one reference panel $l_b$ with equal probability and with replacement from a library of reference-pool panels assembled in advance (Section S-22.3). With $D^{\mathrm{ref}}_{l}(q)$ the difference of reference panel l in query q, the replicate and the interval are

\begin{equation}
\theta^*_b = \frac{1}{n_q}\sum_q c_{bq}\, D^{\mathrm{ref}}_{l_b}(q), \qquad \left[\hat\theta + q^*_{2.5} - \bar\theta^*,\ \hat\theta + q^*_{97.5} - \bar\theta^*\right],
\end{equation}

where $q^*_{2.5}$ and $q^*_{97.5}$ are the percentiles of the $\theta^*_b$ and $\bar\theta^*$ is their mean. The query interval uses the test panel's own $D_q$ in place of $D^{\mathrm{ref}}_{l_b}(q)$ (Section S-22.3). Every reference judge labels the same query–passage pairs as the test panel. The query interval and the reference-pool interval are nominal 95\% intervals from 1,000 bootstrap replicates, centred on the panel's estimate.

\emph{Transfer diagnostic [PH].} We split the 33 judges into reference and test pools by team: 62 directed team bisections and leave one team out (Section S-13). The reference-pool interval draws judges from reference panels only (Section S-22.3). T1 is the pool value or difference of all 33 judges, T2 that of the test pool. On the same test panels, query draws and bootstrap counts, we compute the query interval, the widened query interval and the reference-pool interval together (Section S-27). The query designs are team bisection with 10 queries drawn without and with replacement, leave one team out with 10 queries drawn without replacement, and fixed-query readings with all 25 queries in both splits, which have no outer draw. The widened query interval applies the quadrature rule of the allowance (Section 5.4) to each side of the query interval separately: with h the distance from the point estimate to that end, the end moves to the distance $\sqrt{h^2 + (1.96\, s_{\mathrm{ref}})^2}$. Here $s_{\mathrm{ref}}$ is the SD (ddof = 1), across the reference panels, of the mean over the 25 queries of the pair's system difference. The widened query interval contains the query interval by construction. The design uses k = 1, 2, 3 and 5 and five Monte Carlo batches.

\emph{External replication [PH].} In DL2020 and DL2019 each official run is read as submitted. All disjoint panel pairs up to four judges are enumerated, and the reference-pool interval uses three reference designs: same pool, leave one family out and family bisection (Section S-19).

\emph{Interval design check [PH].} The cross-team design draws 10 queries without replacement, whereas the interval resamples with replacement. We repeat it with replacement and report per-pair coverage (Section S-20).

\emph{Robustness.} Readings vary aggregation and metric [R] (Tables S10 to S12). A deduplicated system set, an agreement-selected sub-pool, open-weight system readings and a fixed-budget comparison are [PH] (Sections S-9, S-14, S-15, S-17).

\subsection{Intervals for label reliability}

Each panel and n gives the ICC(C,k) of the sampled items and 95\% intervals scored against $\rho_{\text{pool}}(k)$. The usual intervals hold the judges fixed: (a) the McGraw–Wong F-type interval \citep{mcgraw1996}, (b) the percentile bootstrap over items and (c) over query clusters (B = 500) \citep{efron1993}. Intervals d1 to d4 include the variation between judges. Interval d1 draws k judge slots with replacement from the pool and resamples items. Interval d2 widens (a) in quadrature by the spread that the panel's own leniency induces, from the first-order interaction variance and the variance of $\lambda$ over its k judges. All five are pre-specified [R] (Table S7); the d2 formula was committed after the freeze (deviation, Table S39).

Post hoc [PH], d3 adds a within-panel judge jackknife variance (k ≥ 3) to the item variance of (a). It applies only to panels drawn at random from a declared finite pool. Interval d4 borrows panel variance from non-overlapping judges; d2full replaces the first-order variance of d2 by the exact ordered-probit value. The reference-pool allowance in d4 and in the transfer diagnostic widens an interval $[L, U]$ around its estimate $\hat\theta$ on each side in quadrature by 1.96 times the between-panel SD $s_{\text{panel}}$ of a reference pool:

\begin{equation}
\left[\hat\theta - \sqrt{(\hat\theta - L)^2 + (1.96\, s_{\text{panel}})^2},\ \hat\theta + \sqrt{(U - \hat\theta)^2 + (1.96\, s_{\text{panel}})^2}\right].
\end{equation}

We report coverage of the pool value, coverage of the remaining-items proxy (the panel's coefficient on items outside the sample), the between-panel SD and the exposure ratio, that SD over the interval's standard error. The transfer diagnostic [PH] applies the allowance to (a) with the splits of Section 5.3 (Section S-12). DL2020 and DL2019 enumerate all panels of k = 2, 3 and 4 judges, with leave one family out and family bisection at k = 2 (Section S-19). Study 4 repeats these analyses for the four human judges of NormasTCU [R], with the query-cluster interval (c) added post hoc [PH] (Table S65).

\subsection{Mechanism}

Study 2 builds three scores from each open-weight judge's continuous score E. C is E itself, Q cuts E into four classes at the pooled margin of all judges' labels (equal-marginal relabelling), and O at the judge's own margin. With $V_O$ and $V_Q$ the between-panel variances of ICC(C,k) under O and Q, $M_k = (V_O - V_Q) / V_O$ is the share that disappears under Q. It compares two relabellings and is not an additive decomposition into causes. We compute $M_k$ for k = 2 and 3 from the 8 added judges (MAIN) and the 16 judges (ALL) [R] (Table S5). Post hoc [PH], we repeat it on the 6 added judges left after dropping whole models (SENS).

Pre-specified readings accompany $M_k$: the first-order check, the counterfactual ratio $R_k$, scale granularity, dose response, the system by judge component under C, Q and O, and H2 [R] (Tables S1, S2, S4 to S6, S64).

\subsection{Pre-specified and post hoc analyses, and reporting}

The analysis plan was frozen on 11 November 2026 at 14:18 UTC, recorded by a repository commit (English version: \texttt{ANALYSIS\_\allowbreak{}PLAN.\allowbreak{}md} of the reproducibility package). At the freeze, the added open-weight judges had not been scored, apart from a four-pair test run. No judge's labels had been applied to a system run, and only the column names and row count of the NormasTCU file had been read. Two results were known: a falsification gate on the 33 LLMJudge judges, in which interval (a) covered the pool value for few panels at 2,000 items, and a pilot split on eight open-weight judges, so the primary mechanism reading uses the added judges. After the freeze, and before any label of the added judges was examined, the deletion rule was clarified to apply to model by prompt combinations. Table S68 maps each pre-specified analysis to its result. Paper RQ1 and RQ2 correspond to RQ3 of the frozen plan, paper RQ3 to its RQ1 and paper RQ4 to its RQ2. Seven supplementary plans were frozen before their readings were computed (13 November: E2–E5 and E6; 15 November: E7, E8 and E9; 23 November: E10; 24 November: E11). Their analyses are marked [PH] and read descriptively. Deviations from all eight plans are in Section S-18 (Table S39).

\section{Results}

\subsection{RQ1: System comparisons}

Two disjoint single-judge panels order the 25 systems at a median τ of 0.75 [R] (DL2020 and DL2019: 0.93 and 0.91 [PH]) and disagree on which differences are significant [R].

\textbf{Variance components.} Table 3 sets the variance components of nDCG@10 for the 33 LLM judges beside the human components published by \citet{bodoff2008test} for TREC-4 [R] (Table S12). In a one-judge comparison over 25 queries, the system by judge component takes 44.6\% of the relative error, against 2.7\% for Bodoff's components [PH]. The component is 0.68\% of the total variance; its share of the relative error is large because query and judge main effects drop out of relative comparisons. Relative to the variance between systems, the component is 7.7\% in DL2023 and 0.21\% in Bodoff's data, whose systems lie further apart.

\begin{table}[htbp]
\caption{Variance components of system scores, LLM judges and human judges.}
\footnotesize
\setlength{\tabcolsep}{3pt}
\begin{tabularx}{\linewidth}{>{\hsize=1.452\hsize\raggedright\arraybackslash}X>{\hsize=0.774\hsize\raggedleft\arraybackslash}X>{\hsize=0.774\hsize\raggedleft\arraybackslash}X}
\toprule
 & \textbf{DL2023, 33 LLM judges (nDCG@10)} & \textbf{Bodoff (2008), TREC-4 (MAP, binary)} \\
\midrule
\addlinespace[2pt]
\multicolumn{3}{l}{\textbf{Share of total variance (\%)}} \\
System & 8.86 & 19.13 \\
Query & 27.42 & 40.67 \\
Judge & 18.69 & 0.00 \\
System × query & 11.36 & 32.04 \\
System × judge & 0.68 & 0.04 \\
Query × judge & 23.13 & 3.64 \\
Residual & 9.85 & 4.48 \\
\addlinespace[2pt]
\multicolumn{3}{l}{\textbf{Derived quantities for a one-judge comparison\textsuperscript{a}}} \\
System × judge variance ÷ system variance (\%) & 7.7 & 0.21 \\
Share of relative error, 25 queries (\%) & 44.6 & 2.7 \\
Share of relative error, 48 queries (\%) & 60.8 & 5.0 \\
Eρ², 25 queries & 0.853 & 0.927 \\
\bottomrule
\end{tabularx}
\par\smallskip{\footnotesize \emph{Note.} Share of total variance: Bodoff's variance components as published and the 33-judge analysis of variance of nDCG@10 over 25 systems, 25 queries and 33 judges. The components of the human qrels are in Table S12. With MAP, the LLMJudge system × judge component is 0.42\% of the total variance [R], 9.6\% of the system variance and 50.6\% of the relative error (25 queries) [PH]; with nDCG@20 the values are 0.95\% [R], 10.4\% and 56.6\% [PH]. \textsuperscript{a} Post hoc analysis [PH]: the formulas of Section 5.3 applied to both sets of components; the D study projects the mean of single-judge nDCG@10 (B), which Section S-11 compares with the nDCG@10 of the panel's mean label (A). At k = 1, where A and B coincide, A departs from the 33-judge value by a mean absolute bias of 0.420 of the mean cross-panel SD (Section S-11).\par}
\end{table}

\textbf{Rank agreement.} Two disjoint single-judge panels order the 25 systems with a median τ of 0.75 (5–95\% range 0.25 to 0.87), and 98\% of such pairs fall below 0.90. The median rises to 0.89 at k = 8, where 60\% of the pairs remain below 0.90 [R] (Tables S10, S16). Top-weighted orderings agree less: for single judges the median $\tau_{\mathrm{AP}}$ is 0.63 and the median top-10 τ is 0.42, rising to 0.80 and 0.62 at k = 8. After deduplication to 15 systems the single-judge median stays at 0.75 [PH]. Same-team judge pairs have a median τ of 0.770, cross-team pairs 0.753 and one judge per team 0.760; the median over all pairs equals the cross-team median [PH] (Table S70).

A panel's τ with the human ordering stays between 0.73 and 0.76 across k = 1 to 8, while agreement with the pool rises from 0.84 to 0.93 (Table S16). The panel's sampling error shrinks with k, whereas the distance between the judge pool and the human qrels, a validity question, stays level (Figure 2a).

\begin{figure}[htbp]
\centering
\includegraphics[width=\linewidth,height=0.7\textheight,keepaspectratio]{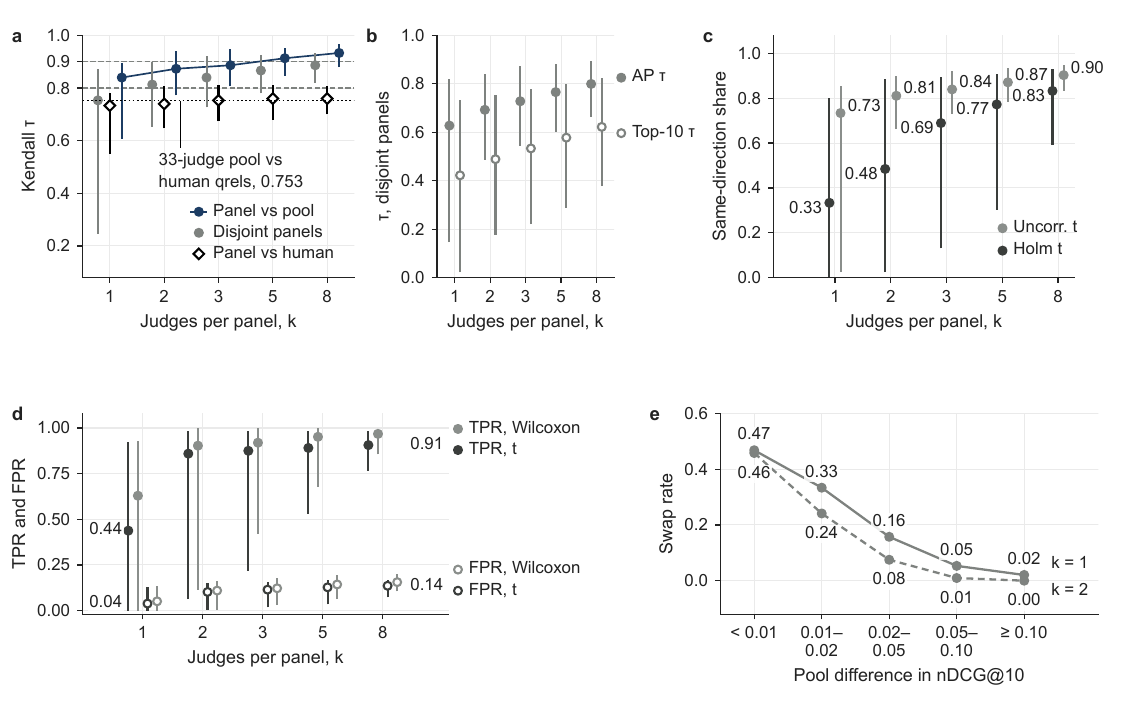}
\caption{In DL2023, disjoint panels agree more as k grows, and a panel's agreement with the human ordering stays level. Points are medians and whiskers the 5th to 95th percentile over panels or panel pairs, not confidence intervals. (a) Kendall τ of nDCG@10 orderings of the 25 systems; dashed lines mark 0.9 and 0.8; the dotted line is τ between the 33-judge pool and the human ordering (0.753, coincidentally equal to the k = 1 median between disjoint panels). (b) $\tau_{\mathrm{AP}}$ and top-10 τ between disjoint panels. (c) Same-direction share under paired t, uncorrected and Holm-corrected, among pairs significant under either of two disjoint panels; no pair is reversed under Holm correction at any k. (d) True- and false-positive rate of a panel's significant pairs against the human qrels, under paired t and Wilcoxon tests, both with Holm correction (Table S15). (e) Swap rate by absolute pool difference in nDCG@10. Units: 528 judge pairs (k = 1), 1,000 panel pairs (k ≥ 2). Panels (a) to (d) are [R]; (e) is [PH]. Full caption: Section S-22.5.}
\end{figure}

\textbf{Significance conclusions.} Among the system pairs significant under either of two disjoint panels, the share significant in the same direction under both is 0.33, 0.48, 0.69, 0.77 and 0.83 for k = 1, 2, 3, 5 and 8 (paired t with Holm; medians over panel pairs: 525 of the 528 single-judge pairs at k = 1, the other three having an undefined share, and 1,000 panel pairs at k ≥ 2) [R] (Tables S11, S14). No reversal occurs under Holm correction at any k. \citet{alaofi2026} compare each LLM's conclusions with those under human labels; here two disjoint LLM panels are compared with each other. The human qrels find 64 of the 300 system pairs significant (paired t with Holm) and the pool of 33 judges finds 98. Against the human qrels, the median single judge detects 0.44 of the differences that the human labels find significant. A second judge raises this to 0.86 (5th percentile 0.06) and eight judges to 0.91, while the false-positive rate rises from 0.04 to 0.14 [R] (Table S15).

\textbf{Power.} The median absolute pool difference between two systems is 0.056 in nDCG@10. At the median over system pairs of the SD of the query-level differences, the paired t-test over 25 queries reaches 80\% power at a difference of 0.076 without correction and 0.140 under Bonferroni correction for 300 pairs [R] (Tables S19 to S21).

\textbf{Swap rate [PH].} Following \citet{voorhees2002topic} and \citet{sanderson2005evaluation}, who varied the query set, the swap rate here varies the panel over fixed queries. A swap is a pair to which two disjoint panels give system differences of different sign; a zero in one panel counts. Two disjoint single-judge panels swap a pair for 0.47 of draws when the pool difference in nDCG@10 is below 0.01 and for 0.02 from 0.10 upward. From k = 2, differences of about 0.05 or more rarely swap (Figure 2e).

\textbf{Robustness.} Median or majority-vote aggregation lowers the agreement between disjoint panels at k = 8 from a median τ of 0.89 under the mean to 0.83 and 0.81 [R] (Tables S10 to S12). Panel dependence persists for nDCG@20 and MAP (Section S-7).

\textbf{Judge sets [PH].} On held-out queries, the agreement-selected sub-pool of 16 judges has a system by judge share of the relative error of 0.112, against 0.281 for all 33 judges (cross-fold medians; Section S-14).

\textbf{External replication on DL2020 and DL2019 [PH].} In the two external collections (Section 4.6), two disjoint single-judge panels order the 59 DL2020 runs at a median τ of 0.933 and the 37 DL2019 runs at 0.907, against 0.75 for the 25 systems of DL2023. Table 4 compares the other readings. Single-judge panels swap system pairs more often in DL2023 in every bin of pool difference; for differences of 0.02 to 0.05 in nDCG@10 the rates are 0.157 in DL2023, 0.017 in DL2020 and 0.015 in DL2019 (Tables S44, S61). Matched to 25 queries and 25 systems, the external collections keep median single-judge τ of 0.907 and 0.888 [PH] (Table S74), against 0.75 [R] in DL2023 (Section 7.3).

\begin{table}[htbp]
\caption{System comparisons, system intervals and label intervals in DL2023, DL2020 and DL2019.}
\scriptsize
\setlength{\tabcolsep}{3pt}
\begin{tabularx}{\linewidth}{>{\hsize=3.024\hsize\raggedright\arraybackslash}Xr>{\hsize=0.325\hsize\raggedleft\arraybackslash}X>{\hsize=0.325\hsize\raggedleft\arraybackslash}X>{\hsize=0.325\hsize\raggedleft\arraybackslash}X}
\toprule
\textbf{Quantity} & \textbf{k} & \textbf{DL2023 (LLMJudge)} & \textbf{DL2020} & \textbf{DL2019} \\
\midrule
\addlinespace[2pt]
\multicolumn{5}{l}{\emph{Design}} \\
Judges (teams or families) & – & 33 runs; 7 teams & 8 judges; 4 families & 8 judges; 4 families \\
Queries & – & 25 & 54 & 43 \\
Systems & – & 25 & 59 & 37 \\
Prompt; scoring support & – & Team prompts; condensed judged list & One prompt; original top 10, unjudged as 0 & One prompt; original top 10, unjudged as 0 \\
\addlinespace[2pt]
\multicolumn{5}{l}{\emph{Common cells: outer draw of 10 queries without replacement}} \\
Reference-pool interval coverage of the pool difference, same pool & 1 & 0.978 [R] & 0.950 [PH] & 0.950 [PH] \\
Reference-pool interval coverage of the pool difference, same pool & 2 & 0.976 [R] & 0.939 [PH] & 0.933 [PH] \\
Reference-pool interval coverage of the pool difference, same pool & 3 & 0.968 [R] & 0.929 [PH] & 0.922 [PH] \\
Same interval, cross-pool bisection (reference judges from the other half of the teams or families) & 1 & 0.963 [PH] & 0.930 [PH] & 0.932 [PH] \\
Same interval, cross-pool bisection (reference judges from the other half of the teams or families) & 2 & 0.963 [PH] & 0.918 [PH] & 0.916 [PH] \\
Same interval, cross-pool bisection (reference judges from the other half of the teams or families) & 3 & 0.958 [PH] & n/a & n/a \\
Same interval, leave one team or family out (reference judges from the remaining teams or families) & 1 & 0.978 [PH] & 0.943 [PH] & 0.941 [PH] \\
Same interval, leave one team or family out (reference judges from the remaining teams or families) & 2 & 0.960 [PH] & 0.922 [PH] & 0.919 [PH] \\
Same interval, leave one team or family out (reference judges from the remaining teams or families) & 3 & 0.963 [PH] & n/a & n/a \\
\addlinespace[2pt]
\multicolumn{5}{l}{\emph{All-query and all-item cells: no outer draw}} \\
Median Kendall τ of two disjoint panels & 1 & 0.753 [R] & 0.933 [PH] & 0.907 [PH] \\
Median top-10 τ of two disjoint panels & 1 & 0.422 [R] & 0.489 [PH] & 0.756 [PH] \\
System × judge share of the relative error of a one-judge comparison & 1 & 0.446 [PH] & 0.576 [PH] & 0.240 [PH] \\
Wilcoxon–Holm same-direction share among pairs significant under either panel, median & 1 & 0.250 [R] & 0.829 [PH] & 0.699 [PH] \\
Swap rate over all system pairs & 1 & 0.144 [PH] & 0.035 [PH] & 0.047 [PH] \\
Coverage of the pool value by label interval (a), all items & 2 & 0.123 [R] & 0.071 [PH] & 0.071 [PH] \\
Coverage of the pool value by label interval (a), all items & 3 & 0.088 [R] & 0.036 [PH] & 0.125 [PH] \\
Coverage of the pool value by the widened label interval (a), cross-pool bisection, all items & 2 & 0.869 [PH] & 0.889 [PH] & 0.889 [PH] \\
\bottomrule
\end{tabularx}
\par\smallskip{\footnotesize \emph{Note.} [R] pre-specified in the frozen analysis plan; [PH] post hoc. n/a: not applicable to the design (family bisection is defined for k = 1 and 2; leaving one family out leaves a test pool of 2 judges). Common cells: 10 queries drawn without replacement, averaged over system pairs, test panels and subsets; all-query cells use all 25, 54 and 43 queries. The system × judge share of the relative error depends on Q, so the three collections are not compared at a common Q (relative-error shares in Table S43). Cross-pool cells weight partitions equally; the DL2023 cross-pool cells come from one Monte Carlo batch of the cross-team analysis (E2). At k = 1, the DL2023 same-pool cell of the reference-pool interval weights the test judges unequally (Section 5.3); Table S79 gives the equal-weight values [PH]. The five-batch values used in Section 6.2 are in Table S78: 0.963, 0.962 and 0.959 for the team bisection (also Table S56) and 0.974, 0.958 and 0.948 for leave one team out, at k = 1, 2 and 3. Wilcoxon–Holm throughout (paired t with Holm, in the text: 0.33). External collections score the original top 10, DL2023 the condensed judged list. External label-interval coverage at k = 4: Table S51. External all-item label coverages enumerate all 28, 56 and 70 panels at k = 2, 3 and 4, giving exact proportions for these finite pools. Monte Carlo SEs for the five-batch DL2023 system-interval checks are reported in Tables S56, S57 and S78.\par}
\end{table}

\subsection{RQ2: Intervals for system differences and their transfer across teams and model families}

The reference-pool interval covers the pool difference more often than the query interval, most clearly for a single judge or few queries, and the added coverage comes with a larger half-width. Coverage is read against two targets: T1, the pool difference over all judges and all queries (33 judges and 25 queries in DL2023), and T2, the pool difference over the test pool. Queries are drawn in two designs. Ten queries drawn without replacement belong to the 25 that define the target, so a finite-population effect raises coverage; ten queries drawn with replacement match the query sampling of the bootstrap. Table 5 compares three intervals on the same draws. The query interval is the percentile bootstrap over queries, centred on the estimate of the test panel, with the test panel held fixed; for k ≥ 2 it is computed on the mean label of the test panel (Section 5.1). The widened query interval extends each side of the query interval in quadrature by $1.96\, s_{\mathrm{ref}}$ (Section 5.3), where $s_{\mathrm{ref}}$ is the SD of the reference panels' system differences, each the mean over 25 queries; it contains the query interval by construction, so its coverage is at least as high and its half-width at least as large; Table 5 shows by how much. The reference-pool interval is defined in Section 5.3 (Equation 2). In the pre-specified tests within the pool, single judges give coverage of 0.84–0.89 for the query interval and 0.98–0.99 for the reference-pool interval over 10 to 25 queries [R] (Table S9). In the post hoc designs, with the judge layer from teams or families absent from the test panel and 10 queries drawn without replacement, the reference-pool interval covers T1 at 0.92–0.97 on average across the splits of the three collections; with replacement, the DL2023 team bisection gives 0.907–0.941 [PH].

\begin{table}[htbp]
\caption{Coverage of the pool difference (T1) and mean half-width of three intervals for a system difference, by reference design (10 queries per draw).}
\scriptsize
\setlength{\tabcolsep}{3pt}
\begin{tabularx}{\linewidth}{lrrr>{\hsize=1.000\hsize\raggedleft\arraybackslash}Xr>{\hsize=1.000\hsize\raggedleft\arraybackslash}X>{\hsize=1.000\hsize\raggedleft\arraybackslash}X}
\toprule
\textbf{Collection} & \textbf{k} & \textbf{Coverage, query} & \textbf{Coverage, widened} & \textbf{Coverage, reference-pool} & \textbf{Half-width, query} & \textbf{Half-width, widened} & \textbf{Half-width, reference-pool} \\
\midrule
\addlinespace[2pt]
\multicolumn{8}{l}{\emph{A. DL2023, same pool (33 reference judges), without replacement, one batch [R]}} \\
DL2023 & 1 & 0.844 & n.c. & 0.978 & 0.082 & n.c. & 0.127 \\
DL2023 & 2 & 0.896 & n.c. & 0.976 & 0.084 & n.c. & 0.107 \\
DL2023 & 3 & 0.911 & n.c. & 0.968 & 0.080 & n.c. & 0.096 \\
DL2023 & 5 & 0.931 & n.c. & 0.965 & 0.080 & n.c. & 0.091 \\
DL2023 & 8 & 0.931 & n.c. & 0.955 & 0.078 & n.c. & 0.084 \\
\addlinespace[2pt]
\multicolumn{8}{l}{\emph{B1. DL2023, team bisection (62 directed splits; 12 to 21 reference judges, mean 16.5), without replacement, five batches [PH]}} \\
DL2023 & 1 & 0.867 & 0.941 & 0.963 & 0.089 & 0.111 & 0.124 \\
DL2023 & 2 & 0.896 & 0.941 & 0.962 & 0.083 & 0.095 & 0.103 \\
DL2023 & 3 & 0.910 & 0.941 & 0.959 & 0.081 & 0.089 & 0.095 \\
DL2023 & 5 & 0.924 & 0.941 & 0.952 & 0.080 & 0.084 & 0.088 \\
\addlinespace[2pt]
\multicolumn{8}{l}{\emph{B2. DL2023, team bisection, with replacement, five batches [PH]}} \\
DL2023 & 1 & 0.805 & 0.903 & 0.941 & 0.086 & 0.109 & 0.127 \\
DL2023 & 2 & 0.834 & 0.895 & 0.932 & 0.080 & 0.093 & 0.105 \\
DL2023 & 3 & 0.848 & 0.892 & 0.922 & 0.078 & 0.087 & 0.095 \\
DL2023 & 5 & 0.861 & 0.887 & 0.907 & 0.077 & 0.082 & 0.087 \\
\addlinespace[2pt]
\multicolumn{8}{l}{\emph{B3. DL2023, leave one team out (23 to 30 reference judges, mean 28.3, at k = 1 to 3; 23, 27 and 28 at k = 5), without replacement, five batches [PH]}} \\
DL2023 & 1 (7 teams) & 0.887 & 0.958 & 0.974 & 0.092 & 0.115 & 0.127 \\
DL2023 & 2 (7 teams) & 0.899 & 0.943 & 0.958 & 0.088 & 0.100 & 0.105 \\
DL2023 & 3 (7 teams) & 0.902 & 0.936 & 0.948 & 0.088 & 0.097 & 0.098 \\
DL2023 & 5 (3 teams) & 0.873 & 0.903 & 0.943 & 0.077 & 0.082 & 0.092 \\
\addlinespace[2pt]
\multicolumn{8}{l}{\emph{C1. DL2020 and DL2019, same pool (8 reference judges), without replacement, one batch [PH]}} \\
DL2020 & 1 & 0.872 & 0.927 & 0.950 & 0.085 & 0.100 & 0.107 \\
DL2020 & 2 & 0.894 & 0.919 & 0.939 & 0.082 & 0.088 & 0.092 \\
DL2019 & 1 & 0.885 & 0.921 & 0.950 & 0.085 & 0.092 & 0.100 \\
DL2019 & 2 & 0.892 & 0.910 & 0.933 & 0.082 & 0.084 & 0.089 \\
\addlinespace[2pt]
\multicolumn{8}{l}{\emph{C2. DL2020 and DL2019, leave one family out (6 reference judges, 2 test judges, 4 splits), without replacement, one batch [PH]}} \\
DL2020 & 1 & 0.878 & 0.929 & 0.943 & 0.086 & 0.100 & 0.106 \\
DL2020 & 2 & 0.890 & 0.912 & 0.922 & 0.083 & 0.088 & 0.091 \\
DL2019 & 1 & 0.884 & 0.919 & 0.941 & 0.086 & 0.093 & 0.100 \\
DL2019 & 2 & 0.885 & 0.902 & 0.919 & 0.082 & 0.085 & 0.088 \\
\addlinespace[2pt]
\multicolumn{8}{l}{\emph{C3. DL2020 and DL2019, family bisection (4 reference judges, 4 test judges, 6 directed splits), without replacement, one batch [PH]}} \\
DL2020 & 1 & 0.874 & 0.920 & 0.930 & 0.086 & 0.099 & 0.102 \\
DL2020 & 2 & 0.892 & 0.910 & 0.918 & 0.082 & 0.086 & 0.088 \\
DL2019 & 1 & 0.881 & 0.913 & 0.932 & 0.085 & 0.091 & 0.097 \\
DL2019 & 2 & 0.892 & 0.905 & 0.916 & 0.082 & 0.084 & 0.087 \\
\bottomrule
\end{tabularx}
\par\smallskip{\footnotesize \emph{Note.} [R] pre-specified in the frozen analysis plan; [PH] post hoc. Block A is one Monte Carlo batch (Table S9), blocks B are means over five batches (Table S78) and blocks C are one batch with 200 query subsets per test panel (Tables S45 and S47). At k = 1, block A weights the test judges unequally (Section 5.3); Table S79 gives the equal-weight values [PH]. The target is T1, the pool difference over all queries: the 33 judges in DL2023 and the eight judges in DL2020 and DL2019. Values are equal-weight means over splits or held-out teams; coverage is the share of system pairs, test panels and query draws for which the interval contains the target. For k ≥ 2 the query interval is computed on the mean label of the test panel. In the widened query interval, $s_{\mathrm{ref}}$ is the SD (ddof = 1) across the reference panels of the mean system difference over 25 queries in DL2023 and over all queries in DL2020 and DL2019, in every cell; each side is widened in quadrature by $1.96\, s_{\mathrm{ref}}$ (Section 5.3). Leave one team out is listed per k with its number of feasible teams, three at k = 5. The largest Monte Carlo SE of coverage is 0.0018 in B1, 0.0016 in B2 and 0.0111 in B3; the SE of each cell is in Table S78. n.c.: not computed (Section S-18). In DL2023 each reference judge labels all 4,420 query–passage pairs; in DL2020 and DL2019 the original top 10 of each official run is scored with the existing judge labels, and unjudged passages count as gain 0. Coverage gaps in percentage points and half-width differences in the text are computed from unrounded values and can differ from differences of the rounded cells. In the supplement, the reference-pool interval is labelled ``Query × judge bootstrap, centred'' in Tables S9 and S79, ``Two-layer'' in Section S-19 and ``Two-layer, reference judges'' in Sections S-13 and S-27.\par}
\end{table}

\textbf{Within the pool.} When the judge layer is drawn from the 33-judge pool that also defines the target (T1), the reference-pool interval covers the pool difference over all queries in 0.955–1.000 of cases across all k and query counts [R] (Table S9). For single judges it covers 0.98–0.99, against 0.84–0.89 for the query interval over 10 to 25 queries. The mean half-width at k = 1 and 25 queries is 0.057 for the query interval and 0.093 for the reference-pool interval. With every judge as the test judge equally often, the query interval covers the pool difference at 0.87–0.90 and the reference-pool interval at 0.98 at each of the four query counts, with mean half-widths of 0.060 and 0.093 at 25 queries; at 10 queries, coverage is below 0.90 for 14 of the 33 judges under the query interval and for one under the reference-pool interval [PH] (Section S-28; Table S79). At 10 queries the query interval covers 0.90–0.93 for k = 2 to 8 and the reference-pool interval 0.96–0.98 (Figure 3a; Table 5, block A).

\begin{figure}[htbp]
\centering
\includegraphics[width=\linewidth,height=0.7\textheight,keepaspectratio]{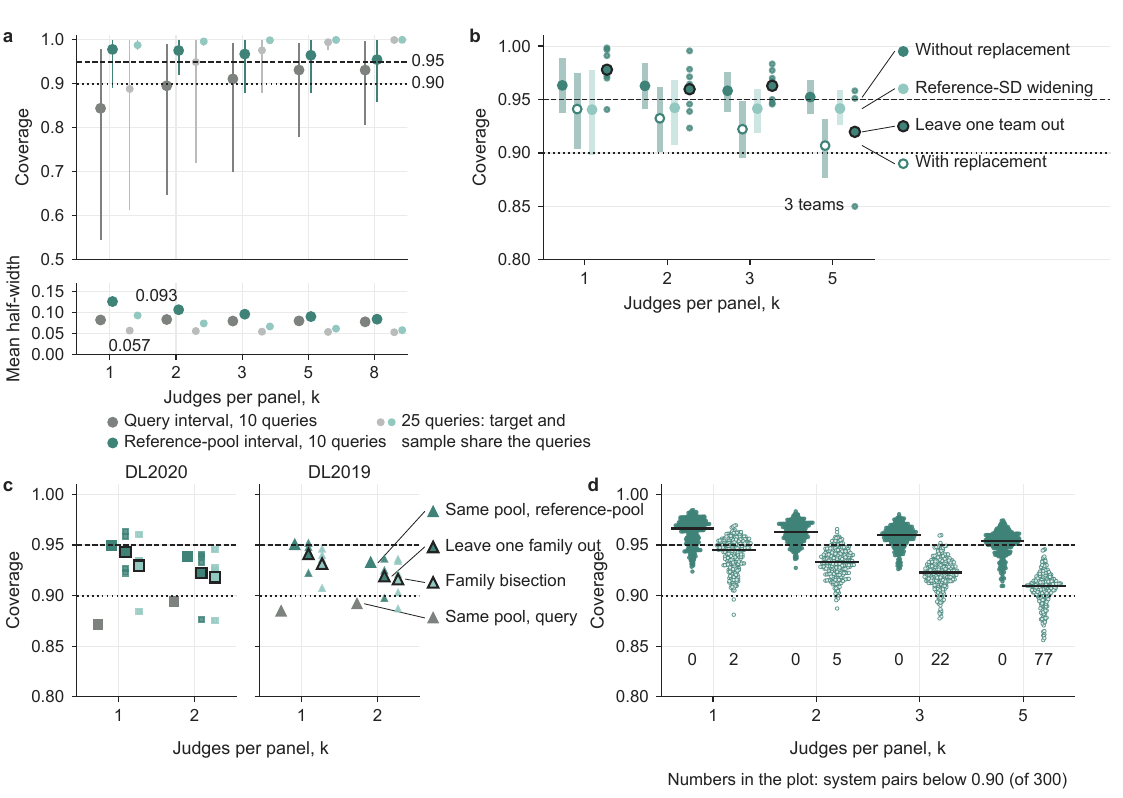}
\caption{Reference-pool intervals cover the pool difference between two systems at 0.96–0.98 for one to eight judges and 10 queries when the judge layer comes from the same pool [R] (a) and, in post hoc analyses, at 0.92–0.97 on average across team and family splits, with 10 queries drawn without replacement (0.907–0.941 with replacement in the DL2023 team bisection) [PH] (b to d). The target is the pool difference over all queries (T1). In (b) to (d), statistics are formed within partitions and averaged with equal weight; dashed and dotted lines mark 0.95 and 0.90. (a) DL2023, judge layer from the same pool; whiskers are the 5th to 95th percentile over draws. (b) DL2023, judge layer from other teams: 62 directed partitions, or leave one team out (7 teams; 3 at k = 5); filled symbols draw queries without replacement, open symbols with replacement. Three series are one Monte Carlo batch: the leave-one-team-out points, the reference-pool interval under team bisection without replacement and the widened query interval under team bisection without replacement (labelled ``Reference-SD widening'' in the panel). The series with replacement is the mean of five batches. Five-batch means of the three team designs are in Table 5 (blocks B1 to B3). (c) DL2020 (squares) and DL2019 (triangles): leave one family out, and family bisection. (d) Coverage of each of 300 system pairs (DL2023, team bisection). Panel (a) is [R]; (b) to (d) are [PH]. Full caption: Section S-22.5.}
\end{figure}

\textbf{Reference judges from other teams [PH].} When the reference pool and the test pool come from different teams and 10 queries are drawn without replacement from the 25, the reference-pool interval covers the pool difference (T1) at 0.952–0.963 for k = 1 to 5, the widened query interval at 0.941 for every k and the query interval at 0.867–0.924 (Table 5, block B1; Figure 3b). The values are equal-weight means over 62 directed partitions of balanced team bisections. With the 10 queries drawn with replacement, the reference-pool interval covers 0.907–0.941, the widened query interval 0.887–0.903 and the query interval 0.805–0.861 (block B2). From k = 1 to k = 5 the mean half-width of the reference-pool interval narrows from 0.127 to 0.087 while its coverage moves from 0.941 to 0.907 (Table 5, block B2); an approximate account consistent with this pattern is that the variance of the judge layer falls about as 1/k while the team-composition offset between the two sides of a bisection does not shrink with k (Section S-20) [PH]. Averaging the labels of more judges narrows the coverage gap between the query interval and the reference-pool interval: with replacement, the query interval covers 13.6 percentage points less at k = 1, 9.8 less at k = 2, 7.4 less at k = 3 and 4.6 less at k = 5. With replacement, the widened query interval is narrower than the reference-pool interval by 0.018, 0.012, 0.009 and 0.005 at k = 1, 2, 3 and 5, and covers 3.8, 3.8, 3.1 and 2.0 percentage points less; without replacement it is narrower by 0.013, 0.008, 0.006 and 0.004 and covers 2.1, 2.1, 1.7 and 1.0 points less. With one team held out, read cell by cell, the reference-pool interval covers 0.974, 0.958, 0.948 and 0.943 (7, 7, 7 and 3 teams at k = 1, 2, 3 and 5), the widened query interval 0.958, 0.943, 0.936 and 0.903, and the query interval 0.887, 0.899, 0.902 and 0.873 (block B3). With 25 queries, target and sample share the queries; these fixed-query readings are kept apart from the 10-query cells. Under bisection they give 0.976–0.999 for the reference-pool interval, 0.971–0.995 for the widened query interval and 0.899–0.990 for the query interval. With one team held out at k = 2 and 3, the widened query interval is 0.002 and 0.003 wider than the reference-pool interval and covers less (0.989 against 0.992 and 0.990 against 0.994). Section S-13 and Table S78 give the test-pool target T2 and the misses by side.

\textbf{Query design and per-pair coverage [PH].} In the five batches of the team bisection (Figure 3b; design in Section 5.3), mean coverage of the reference-pool interval for k = 1 to 5 is 0.952–0.963 when the 10 queries are drawn from the 25 without replacement and 0.907–0.941 when they are drawn with replacement. Under the with-replacement design, single system pairs (averaged over the 62 partitions) have a minimum coverage of 0.856–0.887 for the reference-pool interval, and 2 to 77 of the 300 pairs have batch-averaged coverage below 0.90 (2, 5, 22 and 77 at k = 1, 2, 3 and 5; Tables S57 and S78; Figure 3d); every pair has batch-averaged coverage of at least 0.80. For the widened query interval the count is 129, 190, 227 and 267, and for the query interval 300 at every k. Under the without-replacement design in the team bisection, every pair has batch-averaged coverage of at least 0.90 for the reference-pool interval.

\textbf{Reference judges from other model families [PH].} In the two external collections (Section 4.6), the reference-pool interval covers the pool difference of the eight judges with 10 queries drawn without replacement from the 54 or 43 queries (Table 5, blocks C1 to C3). With the judge layer from the same pool, mean coverage over partitions is 0.950 at k = 1 in both collections. With the judge layer from other families (leave one family out, or family bisection), it is 0.916–0.943 for one or two judges, and the lowest single partition is 0.875 (DL2020, k = 2, family bisection; Figure 3c; Section S-19). In these designs the query interval covers 0.874–0.892, the widened query interval 0.902–0.929 and the reference-pool interval 0.916–0.943. The family designs use reference pools of four or six judges, test pools of two or four judges and test panels of one or two judges. The reference-pool interval covers more often than the query interval, and than the widened query interval where it is computed, in every 10-query cell of Table 5; the gap to the widened query interval is largest in leave one team out at k = 5, where three DL2023 teams are feasible (0.943 against 0.903). With all queries of DL2020 the widened query interval covers more (0.996 against 0.989 in the same pool at k = 1, and 0.996 against 0.983 with one family left out at k = 2; Table S46).

\subsection{RQ3: Label reliability and the transfer of its allowance}

In all three collections, intervals that hold the judges fixed cover the pool value for few panels ([R] in DL2023, [PH] in DL2020 and DL2019). With the reference-pool allowance, coverage is 0.74–0.87 under DL2023 team bisection and 0.42–0.95 with one team held out (equal-weight means) [PH].

The 33-judge pool gives an ICC(C,k) of 0.719, 0.793, 0.865 and 0.911 for k = 2, 3, 5 and 8 and an ordinal Krippendorff's α \citep{hayes2007,krippendorff2019} of 0.535 [R] (Tables S62, S65). The SD of the panel coefficient on all 4,420 items is 0.153, 0.094, 0.048 and 0.024, and two-judge values run from 0.21 to 1.00.

Interval (a) covers the pool value in 0.46, 0.28, 0.17 and 0.12 of two-judge panels at n = 200, 800, 2,000 and 4,420 items. For k = 2 to 8 from n = 2,000 it covers 0.09–0.19 of panels. The item bootstrap (b) agrees, and the query-cluster bootstrap (c) covers 0.30–0.43 [R] (Table S7). Intervals (a) and (b) cover the remaining-items proxy for 0.85–0.97 of panels: both are intervals for the panel's own value, and their half-width shrinks as 1/√n. The exposure ratio (1.96 SD over the median half-width) is about 19 for k = 2 and 3 at n = 4,420 (Figure S3).

Interval d1, which needs the full pool, covers the pool value for every panel [R]. Because d1 resamples the pool that defines the target, this coverage is an internal consistency check for a target defined by the same pool. Its median width at n = 2,000 is 0.69 at k = 2 and 0.10 at k = 8 (Figure 4). Interval d2 widens (a) by the leniency spread of the panel's judges and covers 0.19–0.25 from n = 2,000 [R] (formula committed after the freeze; Section 5.4); d2full, with the exact ordered-probit profile, covers 0.23–0.34 [PH]. Interval d4 borrows the between-panel SD from non-overlapping judges and covers 0.84–0.92 across n = 200 to 4,420 [PH]; at k = 2 the SD from one half of the pool matches the other half (0.145 against 0.143). Interval d3 (judge jackknife) covers 0.91–0.97 for k ≥ 3 across n = 200 to 4,420 [PH] (Table S7).

\begin{figure}[htbp]
\centering
\includegraphics[width=\linewidth,height=0.7\textheight,keepaspectratio]{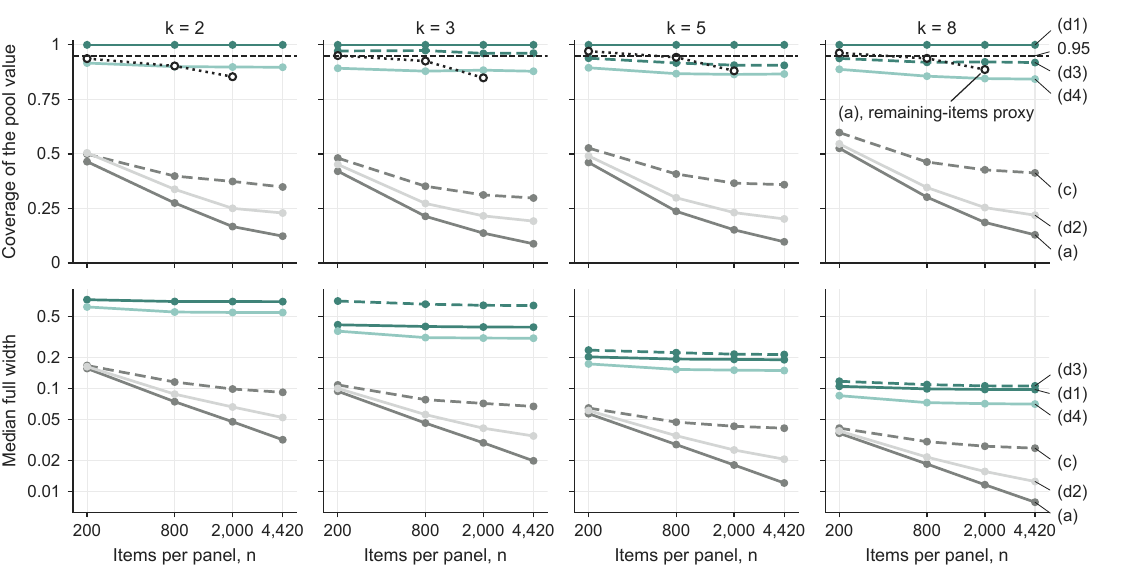}
\caption{Intervals without a resampled or borrowed judge term cover the pool value for few panels and narrow as n grows; intervals with one keep the width that the judge variation sets. Columns: k = 2, 3, 5 and 8 (LLMJudge, 33 judges). The item axis and the width axis are logarithmic. Grey intervals take no judge variation from resampling or from other judges: (a) F-type, (c) query-cluster bootstrap, and d2, which widens (a) by a variance term from the panel's own leniency spread. Teal intervals take judge variation from resampling or from other judges: d1 resamples judges and items (coverage 1.00 in this design), d3 is the judge jackknife (k ≥ 3), d4 borrows panel variance. The dotted line is the coverage of (a) for the remaining-items proxy (none at n = 4,420). Units: 1,000 panels at k = 3, 5 and 8, up to 528 at k = 2. Intervals (a), (c), d1 and d2 are [R] (the d2 formula was committed after the freeze, Table S39); d3 and d4 are [PH]. Full caption: Section S-22.5; all eight intervals: Table S7.}
\end{figure}

At n = 2,000, coverage of (a) at k = 2 and 3 is 0.16 and 0.16 without near-duplicate judges (28-judge pool), 0.20 and 0.14 for team-stratified panels and 0.18 and 0.19 with one judge per team (each draw's seven runs) [R] (Table S63). Same-team panels have the lowest coverage of the pool value (0.07 against 0.18 for cross-team panels at k = 2) [PH].

Across the 33 judges, the scatter of leniency against the quadratically weighted κ \citep{cohen1968} with the human labels [R] has a Spearman correlation of ρ = 0.14 (n = 33 judges, p = 0.44) [PH], and the judge's mean label against the τ with the human ordering has ρ = −0.10 (n = 33, p = 0.57) [PH] (Figure S5; Tables S65 and S69).

\textbf{Transfer diagnostic [PH].} With pools separated by team, the allowance raises coverage of the 33-judge pool value (T1) at n = 4,420 under team bisection to 0.869, 0.817 and 0.738 at k = 2, 3 and 5, and coverage falls as k grows (Figure 5a, b). With one team held out, the set of test teams changes with k, so the cells are read one by one (Figure 5c): 0.949, 0.770 and 0.417 at k = 2, 3 and 5 (equal-weight means over 7, 7 and 3 feasible teams; at k = 5, 0.246 weighted by test panels; Table S71). Under team bisection, the symmetric allowance covers T1 more often than an allowance made asymmetric by the skewness of the reference pool. Without the allowance, bisection coverage of T1 is 0.066–0.112. At k = 5, coverage of the test pool's own value (T2) is 0.754 under bisection and 0.833 with one team held out. The misses come from a shifted target and a reference width that does not carry over (Section S-12).

\begin{figure}[htbp]
\centering
\includegraphics[width=\linewidth,height=0.7\textheight,keepaspectratio]{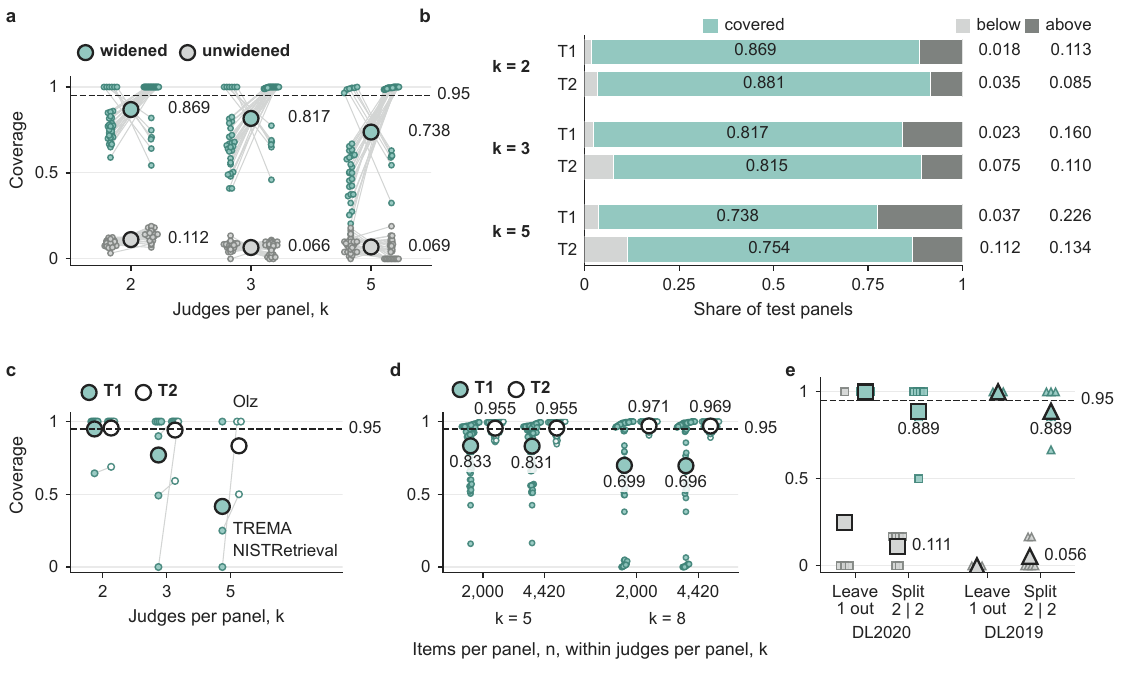}
\caption{An allowance from a reference pool of other teams raises the coverage of the 33-judge pool value at k = 2, 3 and 5 under team bisection (n = 4,420). T1 is the pool value of all judges and T2 that of the test pool alone. Each side of a test panel's interval (a) is widened to $h_{\text{new}} = \sqrt{h^2 + (1.96\, s_{\text{panel}})^2}$ (h, the distance from the estimate to that end; $s_{\text{panel}}$, between-panel SD of ICC(C,k) over reference-pool panels). Small points are partitions or held-out teams, large symbols equal-weight means. (a) DL2023 team bisection, T1, 62 directed partitions. (b) Pool value relative to the interval. (c) DL2023 leave one team out (7 teams; 3 at k = 5). (d) Judge jackknife d3 under team bisection, k = 5 and 8, n = 2,000 and 4,420. (e) DL2020 (squares) and DL2019 (triangles), k = 2, all items, T1. All panels are [PH]. Full caption: Section S-22.5.}
\end{figure}

\textbf{Judge jackknife across teams [PH].} Under team bisection at n = 2,000, d3 covers the pool value (T1) at 0.833 (k = 5) and 0.699 (k = 8), and the test pool's value (T2) at 0.955 and 0.971. The gap between targets reflects the location shift of the team pool and depends on the width of the interval (Figure 5d).

\textbf{External replication on DL20 and DL21 [PH].} On the DL20 and DL21 pools of Arabzadeh and Clarke (Section 4.5), interval (a) covers the pool value for 0.146–0.309 of panels at the full item count.

\textbf{External replication on DL2020 and DL2019 [PH].} In the two collections of Section 4.6, interval (a) covers the pool value of the eight judges for 0.04–0.14 of panels at k = 2 to 4 with all items. With the allowance from a four-judge reference pool under family bisection (k = 2), coverage rises to 0.889 (single partitions 0.50–1.00; Figure 5e; Table 4).

\textbf{Human judges (descriptive).} Six two-judge panels of four NormasTCU human judges have an ICC(C,2) SD of 0.044, against 0.153 for two-judge LLM panels. Interval (a) covers the pool value for four of the six [R] and interval (c) for all six [PH] (Table S65). The exact threshold interaction takes 1.70\% of the observed residual mean square, against 9.4\% for LLMJudge, and the variance of leniency is 0.012, against 0.139. At the system level, in a one-judge comparison over 25 queries, the system by judge component takes 2.7\% of the relative error for Bodoff's TREC-4 judges (Table 3), against 44.6\% for the pool of 33 LLM judges [PH].

\subsection{RQ4: Mechanism}

For the 8 added judges on all 600 pairs, equal-marginal relabelling lowers the between-panel variance in label reliability by about 37\% [R] at k = 2 and by 27\% [R] at k = 3 (interval includes 0), and panel specificity remains.

\emph{Labels, observed.} In LLMJudge the panel coefficient falls with cut-point spread (OLS slope −0.17 to −0.29 and Spearman −0.39 to −0.43 for k = 2 to 8 [R]; 528 panels at k = 2 and 1,000 at k = 3, 5 and 8; Table S64; Figure 6a). On the 600-pair subset, k = 2 and 3 give −0.30 and −0.29 for the 16 open-weight judges (120 and 560 panels), −0.26 and −0.48 for the 8 added judges (28 and 56 panels) and −0.38 and −0.40 for the 33 LLMJudge runs (528 and 5,456 panels) [R] (Table S64). These values are descriptive because panels share judges. The six NormasTCU panels give −0.029 (descriptive) [R] (Table S65).

\begin{figure}[htbp]
\centering
\includegraphics[width=\linewidth,height=0.7\textheight,keepaspectratio]{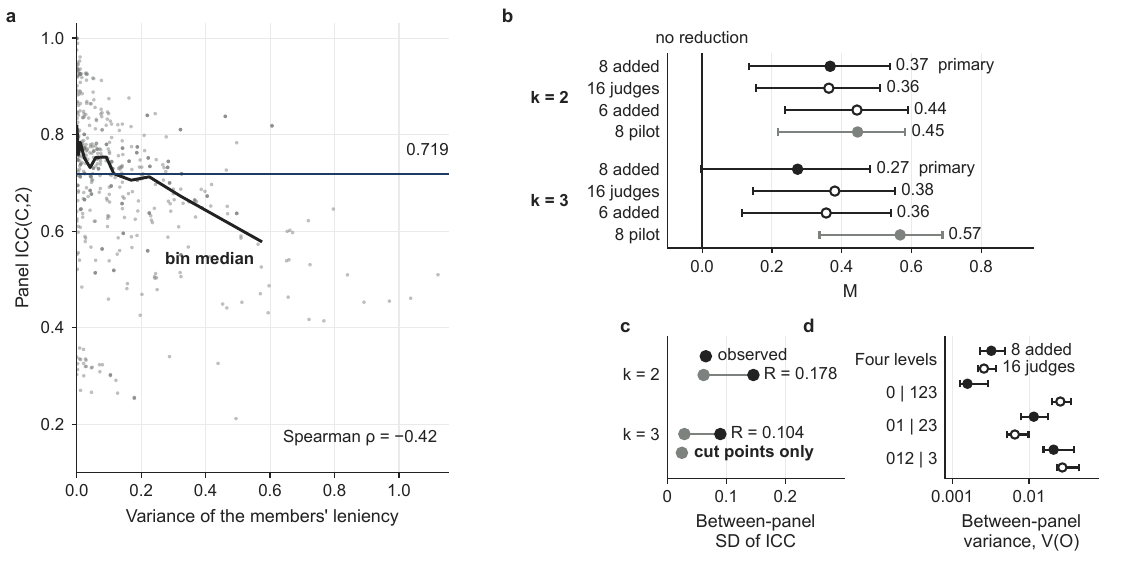}
\caption{Equal-marginal relabelling lowers the between-panel variance in the label reliability of judge panels (8 added judges) by about 37\% (k = 2) and 27\% (k = 3; interval includes 0), and panel specificity remains. (a) 528 two-judge LLMJudge panels: variance of members' leniency against panel ICC(C,2) on all 4,420 items; Spearman ρ is descriptive because panels share judges. (b) M, the share of between-panel ICC(C,k) variance removed by equal-marginal relabelling, for k = 2 and 3: 8 added judges (MAIN), 16 judges (ALL), 6 judges after dropping whole models (SENS; [PH]) and 8 pilot judges; whiskers are 95\% item-bootstrap intervals, conditional on the judges and on the labels built on the full sample (query-cluster bootstrap intervals [PH]: Table S5b); M compares two relabellings and is not an additive decomposition. (c) Between-panel ICC(C,k) SD among the 33 LLMJudge runs on the 600 pairs and among open-weight judges with one shared ordering and the 33 real margins; R is a variance ratio. (d) Between-panel ICC(C,2) variance under each judge's own margins, four levels versus three binary cuts. Panels (b) to (d) are [R] except SENS [PH]; the eight pilot judges in (b) were known at the freeze (Section 5.6). Sensitivity of M to the scoring fallback [PH]: Section 7.3. Full caption: Section S-22.5.}
\end{figure}

\emph{Study 2.} For the 8 added judges (MAIN), relabelling lowers the between-panel variance in ICC(C,2) by about 37\% ($M_2$ = 0.367; 95\% item-bootstrap interval 0.133 to 0.537, judges and full-sample labels held fixed) [R] (Figure 6b). At k = 3, $M_3$ = 0.274 (−0.005 to 0.482). ALL (16 judges) gives 0.363 and 0.380 [R] (Table S5). Resampling whole queries widens the intervals (MAIN $M_2$ 0.008 to 0.568; the ALL interval includes 0) [PH] (Table S5b; scoring-fallback checks: Section 7.3).

With one shared ordering, whichever judge supplies it, and the 33 real label margins, the between-panel ICC SD is 0.06 at k = 2 and 0.03 at k = 3, against 0.15 and 0.09 for the 33 LLMJudge runs on the 600 pairs (variance ratios $R_2$ = 0.178, $R_3$ = 0.104) [R] (Table S5, block B; Figure 6c). Binary cuts shift the between-panel variance in a direction that depends on the cut and judge pool [R] (Table S6; Figure 6d).

\emph{System level.} On the 600-pair subset, the system by judge component of nDCG@10 under own margins (O), equal-marginal relabelling (Q) and the continuous score (C) is 7.0, 2.2 and 6.9 × 10⁻⁵ for the 16 judges and 6.4, 5.3 and 5.6 × 10⁻⁵ for the 8 added judges [R] (Table S2). O lies above Q in both sets, as H1 predicts; the paired O−Q intervals include zero [PH] (Table S3).

For H2, Spearman ρ between a system pair's across-judge variance and boundary-exposure difference is 0.57, 0.63 and 0.57 under O, Q and C for the 16 judges and 0.70 for the 33 LLMJudge runs [R] (Table S4). It is as strong under Q and C as under O and does not isolate a threshold effect (first-order check: Table S1 [R]).

\section{Discussion of results and implications}

\subsection{Theoretical implications}

Earlier studies and ours differ in three conditions: the judges are heterogeneous (leniency variance about 12 times that of the four NormasTCU human judges), the scale is graded, and panels come from a declared pool. Bodoff's conclusion that the system by assessor interaction is negligible holds under his conditions, and our human references give a descriptive comparison: the component takes 2.7\% of the relative error in TREC-4 (25 queries) and a threshold interaction takes 1.70\% of the residual mean square in NormasTCU. In DL2023 the component takes 44.6\% (Section 6.1).

Relative comparisons cancel judge main effects on a continuous scale for measures linear in the gains. On a graded scale, leniency passes through thresholds and can re-enter through the judge by item interaction (Section 5.1), and nDCG divides by an ideal DCG computed from the judge's own labels, a second route for strictness. Rotation designs \citep{zhu2026} treat shared judge effects as cancelling; the two routes above are outside that assumption. In our data, equal-marginal relabelling lowers the between-panel variance in label reliability, and the paired system-level O−Q intervals include zero (Section 6.4); between-panel variation remains after equal-marginal relabelling, so the sampling design keeps the judge layer.

Agreement with human labels or their system ordering addresses validity; an interval that holds the judges fixed measures within-panel precision. Whether another panel reports similar system differences or ICC estimates concerns panel-to-panel stability, which panel-aware intervals assess for the declared pool.

\subsection{Practical implications}

The reference-pool allowance (Section 5.4) transfers as far as the reference pool matches the test pool; Table S67 gives the LLMJudge values as a worked example. For system differences, $\sqrt{2\sigma^2_{sj}/k}$ is the SD contribution of the system by judge interaction for k judges, an average-magnitude reference, not a per-pair threshold. Eight reporting practices follow, complementing general principles for LLM judges \citep{dietz2025principles} (full statements: Section S-22.4).

\textbf{R1. Declare the panel.} State the model and revision, the prompt, k, the judge population and the team membership; in DL2023, same-team panels have the lowest coverage of the pool value [PH] (Section 6.3).

\textbf{R2. Choose queries and judges by target.} For label reliability, set k from the between-panel SD of a reference pool (0.048 at five judges here [R]); for nDCG@10 system comparisons, favour queries for interval width and, for queries drawn without replacement, judges for τ [PH].

\textbf{R3. Give label reliability a panel-aware interval.} For k = 5 and 8 judges drawn at random from a declared finite pool, the judge jackknife d3 covers the pool value at 0.91 and 0.92 with median widths of 0.21 and 0.11 at n = 2,000 [PH] (Table S7); same-team panels lie outside this design and receive no d3 recommendation. In the DL2023 team bisection, d3 covers the pool value at 0.833 and 0.699 and the test pool's value at 0.955 and 0.971 [PH] (Section 6.3; Table S59). For cross-team panels, d3 is therefore reported with the T1 and T2 diagnostic.

\textbf{R4. Where per-judge labels exist, give system differences a reference-pool interval.} For each system pair, resample queries and draw the judge layer from a reference pool, and report the point estimate, the interval and the composition of the reference pool. A validation study with a known pool target and repeated draws also reports the range of pair coverage beside the average. In the DL2023 team bisection with five judges and 10 queries drawn with replacement, single pairs are covered at 0.856–0.946 (mean half-width 0.087) [PH] (Section 6.2; Tables S56 and S57). In the same design, the reference-pool interval covers 0.907 on average, the query interval on the mean label of the test panel 0.861 and the widened query interval 0.887 [PH] (Table 5, block B2).

\textbf{R5. Report agreement between disjoint panels.} Report τ and top-10 τ alongside agreement with human qrels.

\textbf{R6. Report the variance components.} Report the G-study components and the system by judge share of the relative error.

\textbf{R7. For label reliability, add judges when the allowance dominates.} At two judges and n = 2,000, 1.96 times the between-panel SD is 0.30, against an item-interval half-width of 0.024 [R] (Table S62).

\textbf{R8. Release per-judge labels} so that others can resample the panel. Later system comparisons on the same items can then draw the judge layer from the released labels.

\emph{Budget by target [PH].} At equal expected judging calls, queries favour interval half-width under both outer query designs; judges favour τ without replacement, and the eight configurations with queries drawn with replacement cover the pool difference at 0.906–0.938. These directions hold in equal-weight means (partition ranges: Section S-17 and Figure S1). Budgets exclude the reference labels that the reference-pool interval needs on the same items, 4,420 calls per reference judge. A collection maintainer pays this cost once for the judged items (R8).

\subsection{Limitations}

\emph{Collection and judge population.} The primary conclusions belong to the LLMJudge judge population, not a probability sample of all LLM judges, and to one TREC Deep Learning passage collection with 25 queries. A panel of eight holds about a quarter of the 33-judge pool, so between-panel SDs at large k are smaller than in a larger universe with the same judge variance. Llama-3-Instruct 8B is used by six of the seven teams (Section 4.1), so under team splits the reference pool and the test pool still overlap in base models. Team-split coverage therefore describes transfer between teams; transfer to unrelated model families is a separate target. The family splits of DL2020 and DL2019 separate model families; they are small designs, with reference pools of four or six judges, test pools of two or four judges and test panels of one or two judges, and carry no 95\% calibration claim. Within TREMA, the 45 same-team judge pairs have a median τ of 0.693 and a 10th percentile of 0.163 [PH] (Table S70).

\emph{External collections.} In DL2020 and DL2019 the eight judges share one prompt and the systems are official runs; model pool, system pool, query set and scoring support also differ from DL2023, so no single cause is attributed to the gap. The comparison with \citet{bodoff2008test} spans different collections, metrics, label scales and system sets, so the two shares describe their own designs.

\emph{Post hoc status and reference design.} Coverage under other teams or families and the comparison of the three intervals are post hoc, with no pass line and no 95\% calibration claim. Leave one team out has three feasible teams at k = 5. The widened query interval takes $s_{\mathrm{ref}}$ over 25 queries in every DL2023 cell, and the 25-query readings share their queries with the target. Three combinations are not computed (Section S-18): the widened query interval in the same-pool design, the percentile version of the query interval in the team-split designs and the query interval for the mean of the k single-judge nDCG@10 values at k ≥ 2.

\emph{Number of queries.} The coverage of Section 6.2 is measured against the pool difference over the collection's own queries, so a new query population is a separate target, measurable with disjoint query sets.

\emph{System pool.} The 25 systems are public models and several are near-identical; the 15 deduplicated systems and the swap rates by size of difference show that the rank agreement and swap rates persist for systems that differ. LLMJudge reports τ of 0.83 to 0.95 between single LLM judges and the human ordering for the TREC submissions \citep{rahmani2025judging}, and τ depends on how far apart the systems are. \citet{frobe2025assessors} report that LLM assessors favour LLM-based rerankers relative to human assessors; the reference-pool interval quantifies variation among judges and leaves a bias shared by the whole pool in place.

\emph{DL20 and DL21.} They replicate the label-level coverage of panel-conditional intervals in pools of prompt variants of three models and carry no system-level reading.

\emph{Scoring fallback.} The open-weight scoring rule falls back to the seventh generated position when none of the first six is a digit, which applies to 361 of 9,600 judge–pair cells, all among the 8 added judges. Removing the pairs with such a cell (a; 310 pairs remain) or the judge with 230 of them (b) raises $M_k$ for the 16 judges; their item-bootstrap intervals and those of the 8 pilot judges exclude 0 in both variants. For the 8 added judges $M_k$ is 0.10 and 0.18 in (a), with intervals that include 0, and larger in (b); their dose-response correlation changes sign. The size of $M_k$ depends on the pair subset; its point estimate stays positive and $1 - M_k$ is at least 0.317 in every judge set and variant [PH] (Section S-26).

\section{Conclusion}

In LLM relevance assessment, system comparisons and label reliability computed from a few judges describe the panel drawn. A reference-pool interval, which resamples queries and draws the judge layer from a reference pool, covers the system difference under a stated, finite judge pool more often than the query interval, which holds the judges fixed, on the same test panels and query draws, at a larger half-width. In pool-internal tests with one judge and 10 to 25 queries, the query interval covers the pool difference at 0.84–0.89 and the reference-pool interval at 0.98–0.99 [R]. In post hoc analyses, with the reference judges from other teams (DL2023) or other model families (DL2020 and DL2019) and 10 queries drawn without replacement, the reference-pool interval covers the pool difference at 0.92–0.97 (equal-weight mean over partitions). With replacement in the DL2023 team bisection it covers 0.907–0.941, against 0.805–0.861 for the query interval on the test panel's mean label on the same draws [PH]. Evaluations should name the judge pool, declare the panel, give system differences a reference-pool interval where per-judge labels exist, and release per-judge labels, so that later comparisons on the same items can draw the judge layer. For label reliability, the allowance should come from a reference pool that matches the test pool, and the transfer diagnostic should be reported.

\label{declstart}

\section*{Data availability}

The study is a secondary analysis of publicly released data, and no new data were collected from human participants. The LLMJudge label sets and the TREC DL 2023 human qrels are available from the LLMJudge benchmark repository (MIT licence; github.com/llm4eval/LLMJudge-benchmark) \citep{rahmani2024llmjudge}. The NormasTCU human judgments are available from Hugging Face \citep{fernandes2027normastcu}, and the DL20 and DL21 LLM judgments from the public repository of \citet{arabzadeh2025a}. The DL2020 and DL2019 human qrels, LLM judgments and official runs come from the public repository of Fröbe and colleagues (\texttt{webis-de/\allowbreak{}sigir25-llm-inter-annotator-agreement}) \citep{frobe2025assessors}; these data are read from that repository and are not redistributed. The reproducibility package accompanies the journal submission of this article. It holds the scores of the 16 open-weight judges and of the two judges removed by the deletion rule, a call table with one row per stored scoring record (\texttt{datasets/\allowbreak{}LLMJudge/\allowbreak{}judge\_\allowbreak{}calls.\allowbreak{}csv}), a codebook (\texttt{codebook.\allowbreak{}csv}) that defines the fields of the score files, the call table, the run files and the system manifests, the 25 system run files, all analysis code with the stored results, and English versions of the frozen analysis plan and the frozen post hoc addenda (\texttt{ANALYSIS\_\allowbreak{}PLAN.\allowbreak{}md}, \texttt{ADDENDUM.\allowbreak{}md}). Two pilot score files and the call table also hold the stored pilot records of two judges on pairs outside the 600-pair subset of Study 2. From the package root, \texttt{python reproduce.\allowbreak{}py} rebuilds the call table, the supplement in Markdown, Tables 4 and 5 and the figures from the stored results; \texttt{python reproduce.\allowbreak{}py --analyses} first reruns the analyses on the public data that \texttt{reproduce.\allowbreak{}py} lists with their source repositories and that are placed under \texttt{datasets/\allowbreak{}}; and \texttt{python reproduce.\allowbreak{}py --long} includes the \texttt{--analyses} steps and also reruns Studies 1 and 3, the post hoc analyses that read their metric arrays, the comparison of the three intervals and the k = 1 cells with equal-weight test judges, all in resumable chunks. The package is released in a public archive after acceptance. Passage and query texts are not redistributed, apart from up to four words of some queries quoted in stored judge outputs, and are obtained from the original benchmark.
\begin{acks}
The computations were partly performed using the Genkai supercomputer under the program of the Research Institute for Information Technology, Kyushu University, Japan.

This work was supported by the AMD University Program (AUP).

The author received a Waseda University Grant for Special Research Projects (Research Base Creation) for fiscal year 2026.

This work was supported by MEXT Supporting Pioneering Research through AI for 1,000 Discovery challenges Program (SPReAD) Japan Grant Number JPMXP1726306059.

The funders had no role in the study design, data collection and analysis, interpretation of results, preparation of the manuscript or the decision to submit it.
\end{acks}
\label{refstart}
\bibliography{refs}
\end{document}